\documentclass[lettersize,journal]{IEEEtran} 

\IEEEoverridecommandlockouts                              

\usepackage{graphicx} 
\usepackage{amsmath} 
\usepackage{amssymb} 
\usepackage{booktabs} 
\usepackage{float} 
\usepackage[table]{xcolor} 
\usepackage{url} 
\usepackage{tikz}
\usepackage[colorinlistoftodos]{todonotes}
\usetikzlibrary{arrows.meta,fit,positioning,shapes.geometric,calc}
\usetikzlibrary{patterns.meta} 
\usepackage{pgfplots}
\pgfplotsset{compat=1.16}
\usepgfplotslibrary{groupplots} 
\usepackage{comment}

\newif\iffastlatexfigures
\ifdefined\FASTLATEX
  \fastlatexfigurestrue
\fi
\ifdefined\tikzexternalrealjob
  \fastlatexfigurestrue
\fi
\iffastlatexfigures
  \usetikzlibrary{external}
  \tikzset{external/system call={pdflatex \tikzexternalcheckshellescape
    -halt-on-error -interaction=batchmode -output-directory=build
    -jobname "\image" "\texsource"}}
\fi

\definecolor{cLin}{HTML}{0072B2}
\definecolor{cRbf}{HTML}{D55E00}
\definecolor{cMix}{HTML}{009E73}
\definecolor{cSub}{HTML}{56B4E9}
\definecolor{cCj}{HTML}{CC79A7}
\definecolor{rowshade}{HTML}{E8F0F8}
\definecolor{actA}{HTML}{1F3A5F}
\definecolor{actB}{HTML}{8DA9C4}

\newcommand{\norm}[1]{\lVert #1 \rVert}

\title{
Nonlinear Model Order Reduction for Soft Robots:\\ 
A Kernel-based Approach
}

\author{Sizhe Tian$^{1}$, Etienne Ménager$^{2}$, Yinoussa Adagolodjo$^{1}$, Jérémie Dequidt$^{1}$, and Justin Carpentier$^{2}$%
 \thanks{
 $^{1}$Inria, CNRS, Centrale Lille, UMR 9189 CRIStAL, University of Lille,
 Lille, France. {\tt\small \{sizhe.tian, yinoussa.adagolodjo, jeremie.dequidt\}@inria.fr}}
 \thanks{
 $^{2}$Inria and Département d'Informatique de l'École Normale Supérieure,
 PSL Research University in Paris, 75013 Paris, France.
 {\tt\small etienne.menager@irisa.fr, justin.carpentier@inria.fr}
 }}

\begin{document}

\maketitle

\begin{abstract}
The finite element method can accurately simulate soft robot deformation, but its computational cost limits real-time applications.
Model order reduction (MOR) lowers this cost by projecting the dynamics onto a low-dimensional space, usually via a linear basis from proper orthogonal decomposition (POD).
This basis cannot adapt as the robot deforms, which costs accuracy under large nonlinear deformation.
We propose a nonlinear MOR framework that learns a compact representation of deformation from simulation snapshots using kernel principal component analysis.
The learned map provides a reduced basis that adapts to the robot's state while retaining the mechanical equations, actuation constraints, and sparse force evaluation.
We investigate kernel formulations and computational approximations to balance accuracy and runtime.
Evaluation across diverse simulated soft robots explores accuracy, computational efficiency, and data requirements, with applications to forward simulation and inverse control.
Comparisons with linear and nonlinear reduced models show the potential of kernel-based representations to improve accuracy while remaining effective with limited training data.
These results support learned deformation maps as a practical foundation for efficient simulation and model-based control of soft robots undergoing nonlinear deformation.

\end{abstract}



\section{Introduction}
\label{sec:intro}

The compliant bodies of soft robots enable safe, adaptable interactions, making them promising for real-world applications that challenge rigid robots.
Yet this same compliance makes their deformation difficult to predict and control.
The finite element method (FEM) can simulate soft robot deformation with high fidelity by meshing the body into small elements and solving the continuum mechanics on the discrete system. However, accurate FEM simulation is computationally expensive, which limits its use in applications that require repeated evaluation or real-time computation, including reinforcement learning, design optimization, and control.

Despite the many degrees of freedom of the FEM model, soft robots are driven by a limited number of actuators, and their deformations often lie on a low-dimensional manifold~\cite{goury_fast_2018,lee_model_2020}. Model-order reduction (MOR) exploits this feature to reduce the computation time and obtain a reduced-order model (ROM).
Goury and Duriez~\cite{goury_fast_2018} introduce linear MOR to soft robots in two stages. They project the dynamics onto a linear subspace built from simulation snapshots with orthogonal decomposition (POD), and evaluate the internal forces on only a small subset of the elements. The simulation is thus accelerated while mechanical equations are preserved, and the actuation constraints are enforced exactly as in the full-order model.

However,
the reduced subspace is linear and fixed.
When the robot's motion involves large, nonlinear deformations, a fixed linear space represents it inefficiently.
Reaching a desired accuracy then requires a larger subspace and more sampled elements, which diminishes the speedup.
Nonlinear-manifold ROMs address this limitation by replacing the fixed subspace with a nonlinear deformation map that adapts to the current state~\cite{lee_model_2020,barnett_quadratic_2022,fulton_latent-space_2019}.
However, these methods target generic dynamical systems, and their use in soft robot simulation remains limited~\cite{alora_data-driven_2022,alkayas_structure-preserving_2025}.

%
\begin{figure}[!t]
\centering
\colorlet{cman}{green!45!black}
\colorlet{csnap}{red!80!black}
\colorlet{cker}{orange!75!black}
\colorlet{cpod}{black!42}
\colorlet{csub}{violet!70!black}
\def\SAMPLES{0.13/0.55/0.26, 0.32/0.72/0.17, 0.48/0.26/0.30,%
             0.63/0.60/0.21, 0.60/0.90/0.14, 0.74/0.12/0.24}
\begin{tikzpicture}[
    font=\footnotesize,
    mapar/.style={-{Latex[length=1.6mm,width=1.3mm]}, line width=0.9pt},
]

\draw[black!35, line width=0.5pt, dotted]
  (2.38,4.14) -- (6.50,4.14) -- (6.50,6.00) -- (2.38,6.00) -- cycle;
\node[font=\footnotesize, anchor=north] at (4.44,5.93)
  {Feature space $\mathcal{H}$};

\begin{scope}[shift={(2.78,4.46)}, x={(2.72cm,0cm)}, y={(0.72cm,0.86cm)}]
  \filldraw[fill=csub!12, draw=csub, line width=0.7pt]
    (0,0) -- (1,0) -- (1,1) -- (0,1) -- cycle;
  \foreach \f in {0.25,0.5,0.75}{
    \draw[csub!45, line width=0.5pt] (\f,0) -- (\f,1);
    \draw[csub!45, line width=0.5pt] (0,\f) -- (1,\f);}
  \coordinate (O) at (0.08,0.06);
  \draw[csub, -{Latex[length=1.4mm]}, line width=0.7pt] (0.08,0.06) -- (0.40,0.06);
  \draw[csub, -{Latex[length=1.4mm]}, line width=0.7pt] (0.08,0.06) -- (0.08,0.38);
  \foreach \s/\t/\d [count=\i] in \SAMPLES { \coordinate (p\i) at (\s,\t); }
  \coordinate (pk) at (0.84,0.35);
  \node[csub, font=\scriptsize, anchor=north] at (0.35,0.4) {$w_1$};
  \node[csub, font=\scriptsize, anchor=east]  at (0.28,0.35) {$w_2$};
\end{scope}
\foreach \s/\t/\d [count=\i] in \SAMPLES {
  \draw[csnap!55, line width=0.5pt] ($(p\i)+(0,\d)$) -- (p\i);
  \fill[csnap] ($(p\i)+(0,\d)$) circle (1.5pt);
  \draw[csnap, fill=white, line width=0.6pt] (p\i) circle (1.5pt);}
\draw[black!45, line width=0.5pt] ($(pk)+(0,0.40)$) -- (pk);
\node[star, star points=5, star point ratio=2.2, fill=black,
      inner sep=0.7pt] at ($(pk)+(0,0.40)$) {};
\node[star, star points=5, star point ratio=2.2, draw=black, fill=white,
      line width=0.5pt, inner sep=0.7pt] at (pk) {};
\draw[black!65, -{Latex[length=1.4mm]}, line width=0.7pt,
      dash pattern=on 2.2pt off 1.6pt] (O) -- ($(O)+(0,0.82)$);
\node[black!65, font=\scriptsize, anchor=south] at ($(O)+(0,0.82)$) {$w_3$};

\node[inner sep=0pt] at (2.05,1.90) {%
\begin{tikzpicture}
\begin{axis}[
    width=5.20cm, height=3.45cm, hide axis, view={-40}{22},
    xmin=0, xmax=3.2, ymin=0, ymax=1.8, zmin=-0.40, zmax=1.05, clip=false,
]
\foreach \X in {0.8,1.6,2.4}{
  \addplot3[draw=cman!45, line width=0.5pt, samples=28, samples y=0, domain=0:1.8]
    (\X, x, {0.35*(\X-1.6)^2 - 0.30*(x-0.9)^2});}
\foreach \Y in {0.45,0.9,1.35}{
  \addplot3[draw=cman!45, line width=0.5pt, samples=28, samples y=0, domain=0:3.2]
    (x, \Y, {0.35*(x-1.6)^2 - 0.30*(\Y-0.9)^2});}
\foreach \X in {0,3.2}{
  \addplot3[draw=cman!85, line width=0.7pt, samples=28, samples y=0, domain=0:1.8]
    (\X, x, {0.35*(\X-1.6)^2 - 0.30*(x-0.9)^2});}
\foreach \Y in {0,1.8}{
  \addplot3[draw=cman!85, line width=0.7pt, samples=28, samples y=0, domain=0:3.2]
    (x, \Y, {0.35*(x-1.6)^2 - 0.30*(\Y-0.9)^2});}
\addplot3[only marks, mark=*, mark size=1.5pt, color=csnap] coordinates {
  (1.024,1.296, 0.06908) (1.536,0.468,-0.05455)
  (2.016,1.080, 0.05085) (1.920,1.620,-0.11968) (2.368,0.216, 0.06608)
};
\draw[fill=black!10, fill opacity=0.5, draw=cpod, line width=0.7pt,
      dash pattern=on 3pt off 1.8pt]
  (axis cs:0.0,0,0.218) -- (axis cs:3.25,0,0.218)
  -- (axis cs:3.25,1.8,0.218) -- (axis cs:0.0,1.8,0.218) -- cycle;
\addplot3[only marks, mark=*, mark size=1.5pt, color=csnap] coordinates {
  (0.416,0.990, 0.48822)
};
\draw[fill=cker!40, fill opacity=0.72, draw=cker, line width=0.7pt]
  (axis cs:2.388,0.28,0.1071) -- (axis cs:2.988,0.28,0.5641)
  -- (axis cs:2.988,0.98,0.6775) -- (axis cs:2.388,0.98,0.2205) -- cycle;
\node[star, star points=5, star point ratio=2.2, fill=black,
      inner sep=0.7pt] at (axis cs:2.688,0.63,0.39233) {};
\node[black, inner sep=1.2pt, font=\scriptsize, anchor=west]
  at (axis cs:3.68,0.45,0.18) {$u_k$};
\draw[black!75, -{Latex[length=1.1mm,width=0.9mm]}, line width=0.7pt]
  (axis cs:3.66,0.45,0.16) -- (axis cs:2.82,0.58,0.36);
\node[cker, fill=white, fill opacity=0.88, text opacity=1,
      inner sep=1.2pt, font=\scriptsize, anchor=south west]
  at (axis cs:2.72,0.73,1.16) {$J(q_k)$};
\draw[cker, -{Latex[length=1.1mm,width=0.9mm]}, line width=0.7pt]
  (axis cs:3.3,0.75,1.12) -- (axis cs:3.3,0.90,0.55);
\end{axis}
\end{tikzpicture}};
\node[font=\footnotesize, anchor=north] at (1.55,3.10)
  {Physical space $\mathbb{R}^n$};

\begin{scope}[shift={(5.72,1.04)}, x={(2.72cm,0cm)}, y={(0cm,1.34cm)}]
  \filldraw[fill=csub!12, draw=csub, line width=0.7pt]
    (0,0) -- (1,0) -- (1,1) -- (0,1) -- cycle;
  \foreach \f in {0.25,0.5,0.75}{
    \draw[csub!45, line width=0.5pt] (\f,0) -- (\f,1);
    \draw[csub!45, line width=0.5pt] (0,\f) -- (1,\f);}
  \draw[csub, -{Latex[length=1.4mm]}, line width=0.7pt] (0.04,0.05) -- (0.25,0.05);
  \draw[csub, -{Latex[length=1.4mm]}, line width=0.7pt] (0.04,0.05) -- (0.04,0.35);
  \foreach \s/\t/\d [count=\i] in \SAMPLES { \coordinate (r\i) at (\s,\t); }
  \coordinate (rk) at (0.84,0.35);
  \node[csub, font=\scriptsize, fill=csub!12, inner sep=0.5pt,
        anchor=south] at (0.25,0.085) {$q_1$};
  \node[csub, font=\scriptsize, fill=csub!12, inner sep=0.5pt,
        anchor=west]  at (0.075,0.33) {$q_2$};
\end{scope}
\foreach \i in {1,...,6}{
  \draw[csnap, fill=white, line width=0.6pt] (r\i) circle (1.5pt);}
\node[star, star points=5, star point ratio=2.2, draw=black, fill=white,
      line width=0.5pt, inner sep=0.7pt] at (rk) {};
\node[font=\scriptsize, fill=csub!12, inner sep=0.5pt, anchor=south]
  at ($(rk)+(0,0.09)$) {$q_k$};
\node[font=\footnotesize, anchor=north, align=center] at (7.08,3.05)
  {Reduced space $\mathbb{R}^m$\\[-1pt]
   {\scriptsize\color{csub}$\mathrm{span}\{w_1,\dots,w_m\}$}};

%
\draw[mapar, black!65] (2.28,3.17) -- (2.82,4.18);
\node[black!65, font=\scriptsize, anchor=east] at (2.46,3.67) {$\phi$};
\draw[mapar, black!65] (3.28,4.18) -- (2.74,3.17);
\node[black!65, font=\scriptsize, anchor=west] at (3.10,3.67) {$\phi^{-1}$};

\draw[mapar, csub] (6.42,4.18) -- (7.30,3.15);
\node[csub, font=\scriptsize, anchor=west] at (6.95,3.67) {Truncate};
\draw[mapar, csub] (6.84,3.15) -- (5.96,4.18);
\node[csub, font=\scriptsize, anchor=east] at (6.31,3.67) {$\Psi_\phi$};

\draw[mapar, cker]
  (5.6,1.1) .. controls (4.95,0.85) and (4.2,0.90) .. (3.3,1.3);
\node[font=\scriptsize, inner sep=0pt, anchor=south]
  at (4.62,1.05)
  {$\Psi=\phi^{-1}\!\circ\Psi_\phi$};

\end{tikzpicture}
\caption{\textbf{Overview of the proposed method}. Deformations lie
on a curved manifold that the linear POD subspace (grey dashed) fails to
capture. Kernel PCA lifts the snapshots (filled red dots) through \(\phi\)
into a feature space \(\mathcal H\), where a linear subspace (violet) fits
them, and truncation (open red dots) leaves the reduced coordinates in
\(\mathbb R^m\). Mapping the reduced coordinates back to the physical
space through \(\mathcal H\) gives the deformation map \(\Psi=\phi^{-1}\circ\Psi_\phi\), whose Jacobian \(J(q)\)
is the state-dependent basis, drawn as the tangent at \(u_k\).}
\label{fig:overview}
\end{figure}
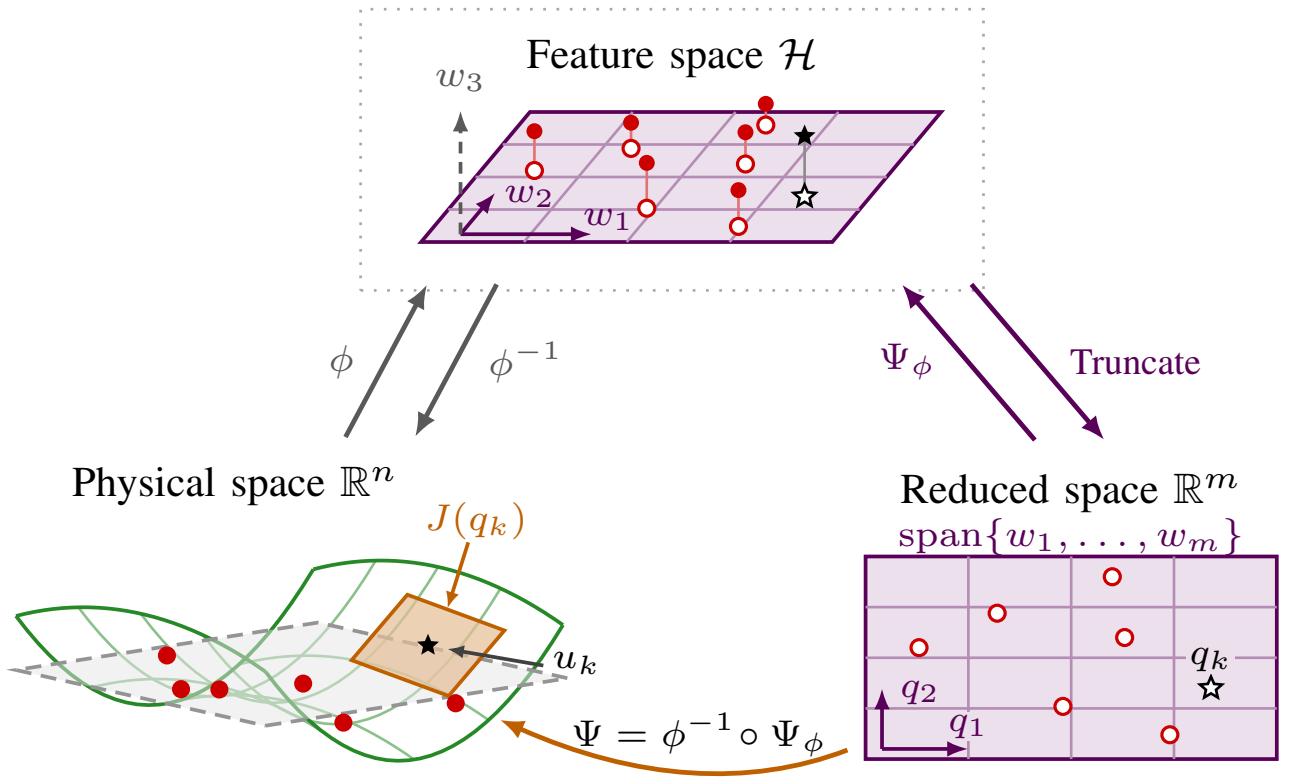

To address this gap, we propose an MOR pipeline for soft robots whose reduced space is linked to the physical space by a nonlinear deformation map (Fig.~\ref{fig:overview}).
We construct this map using kernel methods from machine learning~\cite{scholkopf_learning_2002}, which capture nonlinear relationships between deformation snapshots through an implicit feature space.
These methods are naturally data-driven: the representation is built from kernel evaluations between observed snapshots and thus adapts to the sampled deformations.
Kernel PCA~\cite{scholkopf_nonlinear_1998} identifies the directions of greatest variance in this feature space, allowing a small number of dominant components to encode nonlinear deformation patterns that a fixed linear basis may represent inefficiently.
Our contributions are:
\begin{enumerate}
    \item A nonlinear MOR framework based on kernel PCA for soft robots that replaces the fixed linear basis with the Jacobian of a learned deformation map, yielding a state-dependent reduced basis while preserving actuation constraints and sparse force evaluation.
    \item A study of the kernel PCA deformation map with a closed-form Jacobian, two Jacobian approximations that reduce per-step cost, and multiple kernel learning (MKL) that combines several bandwidths to cover a wide range of snapshot distances.
    \item An extensive benchmark on six simulated robots with varied topologies and actuation mechanisms, evaluating the accuracy and runtime of the pipeline against linear POD and three other nonlinear maps in forward simulation and sparse sampling. We also evaluate the pipeline in inverse control, and the effect of the convective term that the state-dependent basis introduces.
    \item An open-source implementation extending the MOR plugin of SOFA~\cite{faure_sofa_2012} with learned nonlinear deformation maps and their reduced bases for soft robot simulation and inverse control.
\end{enumerate}

This paper is organized as follows: Section~\ref{sec:related} reviews related work. Section~\ref{sec:methods} presents the nonlinear MOR framework, Section~\ref{sec:results} reports the experiments, and Section~\ref{sec:conclusion} concludes the paper.

\section{Related Work}
\label{sec:related}

Our approach draws on reduced-order modeling for soft robots, nonlinear-manifold reduction, and kernel methods. We review these three strands of work, focusing on how they represent deformation and retain the mechanics needed for simulation and control.

\smallbreak
\noindent\textbf{Reduced-order models for soft robots.}
Soft robot ROMs lower computational cost by reducing different components of the simulation or replacing it with a surrogate.
Chenevier et al.\ precompute a soft-finger ROM with Proper Generalized Decomposition for real-time control~\cite{chenevier_reduced-order_2018}.
Bruder et al.\ learn Koopman operator models for model predictive control~\cite{bruder_data-driven_2021}.
Sharma et al.\ learn structure-preserving linear ROMs via Lagrangian Operator Inference~\cite{sharma_data-driven_2024}.
Navez et al.\ learn the condensed FEM model for embedded control and design~\cite{navez_modeling_2025}.
Most of these methods target a specific robot or task, or they replace the FEM simulation with a surrogate that loses the forward mechanical equations.

More relevant to this paper is the projection-based MOR proposed by Goury and Duriez~\cite{goury_fast_2018}.
It combines POD, Lagrange-multiplier constraints, and energy-conserving sampling and weighting (ECSW). POD reduces the state dimension~\cite{sirovich_turbulence_1987}, while ECSW
reduces the cost of force assembly~\cite{farhat_dimensional_2014,farhat_structure-preserving_2015}.
Tonkens et al.\ extend this framework to optimal control by approximating the reduced forces with a piecewise affine model in place of ECSW~\cite{tonkens_soft_2021}.
In this approach, the subspace remains fixed, and nonlinearity enters only by switching between a finite set of linearized models.

\smallbreak
\noindent\textbf{Nonlinear-manifold reduction.}
Nonlinear-manifold ROMs replace a fixed linear basis with a nonlinear mapping.
In the context of general reduction, Lee and Carlberg project the dynamics onto nonlinear manifolds using deep autoencoders, but leave hyper-reduction unaddressed, so the cost of nonlinear force assembly remains~\cite{lee_model_2020}.
Fulton et al.\ pair an autoencoder subspace with force evaluation on a weighted subset of elements, but their formulation includes no constraints or actuation~\cite{fulton_latent-space_2019}.
Barnett and Farhat combine a quadratic approximation manifold with ECSW, but the nonlinearity is restricted to a prescribed quadratic form~\cite{barnett_quadratic_2022}.

For soft robots, Alora et al.\ learn reduced dynamics on spectral submanifolds from data for optimal control~\cite{alora_data-driven_2022}.
The reduced model works around one equilibrium point and does not enforce mechanical constraints.
For slender soft robots, Alkayas et al.\ obtain a structure-preserving nonlinear reduction by replacing linear strain modes with an autoencoder on a Cosserat-rod model~\cite{alkayas_structure-preserving_2025}.

\smallbreak
\noindent\textbf{Kernel methods for model reduction.}
Kernel methods are a family of techniques that turn a linear algorithm into a nonlinear one through the kernel trick, which replaces inner products with kernel evaluations.
Sch\"olkopf et al.\ introduce kernel PCA, which constructs nonlinear coordinates implicitly in a reproducing-kernel Hilbert space~\cite{scholkopf_nonlinear_1998}, and Mika et al.\ study the associated pre-image problem of mapping these coordinates back to a physical state~\cite{mika_kernel_1998}.
D{\'\i}ez et al.\ adapt this construction to parametric model reduction through kernel POD, but target linear parametric problems and do not necessarily reduce computational cost~\cite{diez_nonlinear_2021}.
MKL combines several base kernels into one kernel instead of selecting a single kernel and its parameters~\cite{gonen_multiple_2011}.


\section{Methods}
\label{sec:methods}

We first recall the constrained, hyper-reduced linear MOR formulation we build on, then generalize its fixed basis to a state-dependent one. We then derive this basis using kernel PCA and introduce alternatives for comparison.

\subsection{Linear Model Order Reduction}
\label{sec:linear_mor}

Following Goury and Duriez~\cite{goury_fast_2018}, we consider a soft robot meshed with finite elements like tetrahedra, with nodal positions \(X\in\mathbb R^{n}\). Let \(X_0\) denote the rest configuration. The nodal displacement is then \(u=X-X_0\in\mathbb R^{n}\) and the nodal velocity is \(v=\dot u\). The full-order state of the robot is the couple \((u, v)\), governed by the constrained dynamics:
\begin{equation}
    M\,\dot v = p_{\mathrm{ext}}(t)-f(u,v)+H^\top\lambda
    \label{eq:fom}
\end{equation}
where \(M\) is the mass matrix, \(p_{\mathrm{ext}}\) the external load, \(f\) the internal (material and geometric) forces, and \(H^\top\lambda\) the Lagrange-multiplier forces enforcing actuation and contact constraints. With implicit time integration, \eqref{eq:fom} can be linearized into a constrained linear system:
\begin{equation}
    A\,\Delta v = b + H^\top\lambda
    \label{eq:fom-linearized}
\end{equation}
where \(\lambda\) is determined by a constraint solver. The system matrix \(A=M+h\,\partial f/\partial v+h^2\,\partial f/\partial u\), with time step \(h\), and the residual \(b\), both of dimension \(n\), are assembled at each time step~\cite{goury_fast_2018} and limit the simulation speed.

\noindent\textbf{Reducing the number of degrees of freedom (DOFs).}
The first stage reduces the number of unknowns using POD. We simulate the robot's motion along training trajectories and collect \(T\) full-model snapshots flattened as columns of a matrix \(D=[u_1,\ldots,u_T]\). Then we perform a singular value decomposition (SVD), \mbox{\(D = U\Sigma V^\top\)}, where the columns of \(U\) are the left singular vectors of \(D\), ordered by decreasing singular values in \(\Sigma\). We take the leading \(m\) left singular vectors to form the reduced basis \(\Phi\in\mathbb R^{n\times m}\). The displacement and the velocity change are then projected onto the reduced space spanned by \(\Phi\):
\begin{equation}
    u = \Phi\,q,\qquad \Delta v=\Phi\Delta\dot q,\quad q\in\mathbb R^m,\ m\ll n
    \label{eq:pod}
\end{equation}
where \(q\) is the vector of reduced coordinates.
Substituting~\eqref{eq:pod} into the linearized system~\eqref{eq:fom-linearized} and projecting by \(\Phi^\top\) (Galerkin projection) gives the reduced system of dimension \(m\):
\begin{equation}
    \Phi^\top A\,\Phi\,\Delta\dot q=\Phi^\top b+\Phi^\top H^\top\lambda
    \label{eq:galerkin-pod}
\end{equation}

\noindent\textbf{Reducing the size of the assembled forces.}
Even though the reduced system~\eqref{eq:galerkin-pod} evolves in a reduced space, assembling internal forces still needs to iterate over all mesh elements to build \(A\) and \(b\). The second stage (hyper-reduction) targets this cost with the ECSW method~\cite{farhat_dimensional_2014}.
The internal forces \(f\) can be expressed as a sum of the elemental contributions \(f_e\) over all elements \(e\).
ECSW approximates this sum over a small element set \(\mathcal R\) with nonnegative weights \(\xi_e\):
\begin{equation}
    \Phi^\top f = \sum_{e}\Phi_e^\top f_e \approx \sum_{e\in\mathcal R}\xi_e \Phi_e^\top f_e
    \label{eq:ecsw-approx}
\end{equation}
where \(\Phi_e\) is the restriction of \(\Phi\) to element \(e\)'s DOFs.
The weights \(\xi_e\), stacked in a vector \(\xi\), can be found by solving
\begin{equation}
    \min_{\xi\ge0}\ \|\xi\|_0
    \quad\text{s.t.}\quad
    \|\mathcal G\xi-\mathcal G\mathbf 1\|_2\le\tau\,\|\mathcal G\mathbf 1\|_2
    \label{eq:ecsw-nnls}
\end{equation}
where \(\mathcal{G}\) is the matrix of projected contributions, \(\mathbf 1\) is the vector of ones, and \(\tau\) is a predefined tolerance.
\(\mathcal G\) is constructed by running the training trajectories, collecting the projected contributions \(\Phi_e^\top f_e\) at each state, and stacking them. The row-wise sum \(\mathcal G\mathbf 1\) then gives the assembled term \(\Phi^\top f\) at every training state.
The problem is combinatorial, and in practice it is solved approximately via nonnegative least squares (NNLS)~\cite{lawson_solving_1995,farhat_dimensional_2014}.
Only the \(|\mathcal R|\) selected elements are assembled online, giving a constrained ROM fast enough for real-time control. We refer to this selected element set as the reduced mesh~\cite{farhat_dimensional_2014}.

In this pipeline, the reduced basis \(\Phi\) is fixed, so every reconstruction is confined to a single linear subspace even though the deformations might lie on a curved manifold. We next generalize it to a nonlinear, state-dependent basis.

\subsection{Nonlinear MOR via a State-Dependent Basis}
\label{sec:decoder-interface}

We replace the linear map \(u=\Phi q\) with a nonlinear deformation map \(\Psi:\mathbb R^m\to\mathbb R^n\) (Fig.~\ref{fig:overview}). The reduced coordinates \(q\) map to the displacement and velocity as
\begin{equation}
    u=\Psi(q), \qquad v=J(q)\dot q,
    \qquad J(q)=\frac{\partial\Psi}{\partial q}
    \label{eq:nonlinear-map}
\end{equation}
where \(J(q)\) is the Jacobian of the map.
Then the acceleration is
\begin{equation}
    \dot v = \frac{\mathrm d}{\mathrm dt}\bigl(J(q)\dot q\bigr)
    = J(q)\,\ddot q + \dot J(q)\,\dot q
    \label{eq:acceleration}
\end{equation}
Substituting \eqref{eq:acceleration} into the constrained dynamics~\eqref{eq:fom} and projecting by \(J(q)^\top\) (manifold Galerkin projection~\cite{lee_model_2020}) gives the reduced system:
\begin{equation}
    M_r(q)\,\ddot q + C_r(q,\dot q)\,\dot q
    =J(q)^\top\bigl(p_{\mathrm{ext}}-f+H^\top\lambda\bigr)
    \label{eq:tangent-galerkin}
\end{equation}
where \(M_r(q) = J(q)^\top M J(q)\) is the reduced mass matrix, and \(C_r(q,\dot q)\,\dot q = J(q)^\top M \dot J(q)\,\dot q\) is the convective term that accounts for the variation of the Jacobian along the motion~\cite{jain_quadratic_2017,jain_hyper-reduction_2019}.
By the chain rule, \(\dot J(q)=(\partial J/\partial q)\,\dot q\), so the convective term is quadratic in the reduced velocity \(\dot q\).
Linear POD is a special case where \(\Psi(q)=\Phi q\). Its Jacobian \(J(q)=\Phi\) is constant, and therefore \(\dot{J}(q)=0\).

In most parts of the paper, the motion is slow, so we neglect the convective term in~\eqref{eq:tangent-galerkin} and use the first-order approximation \(\Delta v\approx J(q)\Delta\dot q\), with \(J(q)\) held fixed over the time step. The effect of the convective term is evaluated in Sec.~\ref{sec:convective-term}. Integrating the resulting equation implicitly in time, as for~\eqref{eq:fom}, gives
\begin{equation}
    J(q)^\top A J(q)\,\Delta\dot q
    =J(q)^\top b+J(q)^\top H^\top\lambda
    \label{eq:tangent-galerkin-approx}
\end{equation}
Comparing with~\eqref{eq:galerkin-pod}, the linear basis \(\Phi\) is replaced by the Jacobian \(J(q)\) of the nonlinear deformation map.
This approximation holds within a small neighborhood of the current state. The reduced system matrix \(J(q)^\top A J(q)\) is updated at each time step.

Hyper-reduction follows the linear formulation. Each projected element contribution of the internal forces \(f\) in~\eqref{eq:ecsw-approx} becomes \(J_e^\top f_e\), with the Jacobian evaluated at each training state.
The reduced mass matrix \(M_r(q)\) is computed over all nodes, as is the convective term when it is included.
During simulation, the physical state is updated with the first-order approximation of~\eqref{eq:nonlinear-map}:
\begin{equation}
    u_{k+1}\approx u_k+J(q_k)\Delta q_k
    \label{eq:local-update}
\end{equation}
where \(k\) is the time-step index. This avoids evaluating the exact map \(u=\Psi(q)\) at each step.

The method can be used with any deformation map \(\Psi\), linear or nonlinear, as long as its Jacobian \(J\) and its transpose \(J^\top\) can be computed.

\subsection{Kernel PCA Deformation Map}
\label{sec:kpca-mapping}

\subsubsection{Kernel PCA}
The POD step in \S\ref{sec:linear_mor} performs a principal component analysis (PCA) on the snapshots \(u_1,\ldots,u_T\) and spans the reduced space with the principal components, so every reconstructed deformation \(u=\Phi q\) is a linear combination of the snapshots.

Kernel PCA (kPCA) is a nonlinear generalization of PCA. It lifts the snapshots into a high-dimensional feature space \(\mathcal H\) through a feature map \(\phi:\mathbb R^n\to\mathcal H\) and performs PCA in this space.
The kernel is a measure of similarity between snapshots, defined as the inner product in \(\mathcal H\), \mbox{\(k(x,y)=\langle\phi(x),\phi(y)\rangle\)}.
The PCA in the feature space requires only the pairwise kernel values~\cite{scholkopf_nonlinear_1998}, collected in the Gram matrix \(K_{ij}=k(u_i,u_j)\).

In practice, we center the snapshots in the feature space, and use \(\phi(u_j)-\bar\phi\), where \(\bar\phi=T^{-1}\sum_{j}\phi(u_j)\) is their mean over the \(T\) snapshots. The centered Gram matrix is then \mbox{\(K_c=\Pi K\Pi\)}, with \mbox{\(\Pi=I-T^{-1}\mathbf 1\mathbf 1^\top\)} the centering operator, and \mbox{\(\tilde k(x,y)=\langle\phi(x)-\bar\phi,\,\phi(y)-\bar\phi\rangle\)} is the centered kernel.

Similar to PCA, kPCA seeks the principal directions in the feature space. Each principal direction is a linear combination of the snapshots in \(\mathcal H\):
\begin{equation}
    w_i=\sum_{j}\alpha_{ij}\,(\phi(u_j)-\bar\phi)
    \label{eq:kpca-direction}
\end{equation}
where \(\alpha_i=(\alpha_{i1},\ldots,\alpha_{iT})\) is the \(i\)-th eigenvector of \(K_c\), scaled so that \(w_i\) has unit norm~\cite{scholkopf_nonlinear_1998}.
Then a centered snapshot can be expanded in this basis as \mbox{\(\phi(u)-\bar\phi=\sum_{i=1}^{T} q_i\,w_i\)}, where the \(q_i\) are its coordinates. Each coordinate is computed from kernel values as
\begin{equation}
  q_i=\sum_{j}\alpha_{ij}\,\tilde k(u,u_j).
  \label{eq:kpca-coords}
\end{equation}
We truncate the expansion to keep the first \(m\) principal directions with the largest eigenvalues. This gives the reduced coordinates \(q=(q_1,\ldots,q_m)\), with the coefficients \(\alpha\) as a stack of the corresponding \(\alpha_i\).
Then we obtain the feature-space reconstruction \(\Psi_\phi:\mathbb R^m\to\mathcal H\)
\begin{equation}
    \Psi_\phi(q)=\bar\phi+\sum_{i=1}^{m} q_i\,w_i
    \label{eq:feature-reconstruction}
\end{equation}
which can be seen as an approximation of \(\phi(u)\).

\subsubsection{Jacobian of the Deformation Map}
The deformation map \(\Psi\) can be obtained by mapping the feature-space reconstruction \(\Psi_\phi(q)\) back to the physical space. This is known as the pre-image problem~\cite{mika_kernel_1998}. So \(\Psi\) is the composition \mbox{\(\Psi=\phi^{-1}\circ\Psi_\phi\)}, where \(\phi^{-1}:\mathcal H\to\mathbb R^n\) denotes the pre-image map (Fig.~\ref{fig:overview}).
The chain rule of the composition gives:
\begin{equation}
J(q)= \frac{\partial\Psi}{\partial q}=\frac{\partial\phi^{-1}}{\partial\Psi_\phi}\,\frac{\partial\Psi_\phi}{\partial q}
= \frac{\partial\phi^{-1}}{\partial\Psi_\phi}\,J_\phi
\label{eq:kpca-chain}
\end{equation}
where \(J_\phi=[w_1,\ldots,w_m]\) is the Jacobian of the feature-space reconstruction~\eqref{eq:feature-reconstruction}, which is constant because \(\Psi_\phi\) is affine in \(q\).
The other factor is the Jacobian of the pre-image map \(\phi^{-1}\), evaluated at the reconstruction \(\Psi_\phi(q)\).
Differentiating \mbox{\(\phi^{-1}(\phi(u))=u\)} with respect to \(u\) gives
\begin{equation}
  \Bigl[\frac{\partial\phi^{-1}}{\partial\phi(u)}\Bigr]\Bigl[\frac{\partial\phi}{\partial u}\Bigr]=I_{n}.
  \label{eq:left-inverse}
\end{equation}
For brevity, we write \mbox{\(\mathrm D\phi=\partial\phi/\partial u\)}.
Thus \mbox{\(\partial\phi^{-1}/\partial\phi(u)\)} is a left inverse of \mbox{\(\mathrm D\phi\)}.
By~\eqref{eq:feature-reconstruction}, \mbox{\(\Psi_\phi(q)\)} is an approximation of \mbox{\(\phi(u)\)}, hence
\begin{equation}
  \frac{\partial\phi^{-1}}{\partial\Psi_\phi} \approx \frac{\partial\phi^{-1}}{\partial\phi(u)},
  \label{eq:preimage-approx}
\end{equation}
with negligible error when the state is close to the training snapshots.
As \mbox{\(\mathrm D\phi\)} maps \mbox{\(\mathbb R^n\)} to \mbox{\(\mathcal H\)} with no inverse, we use its Moore--Penrose pseudo-inverse:
\begin{equation}
\frac{\partial \phi^{-1}}{\partial \Psi_\phi}
=\bigl(\mathrm D\phi^\top\,\mathrm D\phi\bigr)^{-1}\mathrm D\phi^\top
=G(u)^{-1}\,\mathrm D\phi^\top
\label{eq:preimage-jacobian}
\end{equation}
where \(G(u)\) is the derivative Gram matrix of Otto et al.~\cite[eq.~(2.31)]{otto_model_2023}.
Substituting~\eqref{eq:preimage-jacobian} into~\eqref{eq:kpca-chain} gives
\begin{equation}
  J(q)=G(u)^{-1}\mathrm D\phi^\top[w_1,\ldots,w_m],
  \label{eq:kernel-jacobian-matrix}
\end{equation}
where each \(w_i\) is a linear combination of the lifted snapshots \(\phi(u_j)\)~\eqref{eq:kpca-direction}. Differentiating the kernel definition \mbox{\(k(u,u_j)=\langle\phi(u),\phi(u_j)\rangle\)} with respect to \(u\) gives \mbox{\(\mathrm D\phi^\top\phi(u_j)=\nabla_u k(u,u_j)\)}~\cite[Lemma~2.6]{otto_model_2023}. Applying this to every snapshot in \(w_i\) yields
\begin{equation}
J(q)_{\cdot i}=G(u)^{-1}\sum_{j=1}^{T}\alpha_{ij}\,\nabla_u k(u,u_j)
\label{eq:kernel-jacobian}
\end{equation}

\subsubsection{Gaussian Kernel}
In this work, we use the Gaussian (RBF) kernel
\begin{equation}
  k_\sigma(x,y)=\exp\Bigl(-\frac{\norm{x-y}^2}{2\sigma^2}\Bigr)
  \label{eq:gaussian-kernel}
\end{equation}
with bandwidth \(\sigma\).
For this kernel, \(G(u)=\sigma^{-2}I\) and \mbox{\(\nabla_u k_\sigma(u,u_j)=-\sigma^{-2}k_\sigma(u,u_j)\,(u-u_j)\)}~\cite[Table~1]{otto_model_2023},
so~\eqref{eq:kernel-jacobian} becomes
\begin{equation}
    J(q)_{\cdot i}=-\sum_{j=1}^{T}\alpha_{ij}\,k_\sigma(u,u_j)\,(u-u_j)
    \label{eq:rbf-tangent-closed}
\end{equation}
The Jacobian is computed from the kernel function alone without explicit evaluation of the feature map.
Its time derivative enters the convective term in~\eqref{eq:tangent-galerkin} through \(\dot J(q)\,\dot q\), which can also be expressed in closed form from kernel functions by differentiating~\eqref{eq:rbf-tangent-closed} in time and multiplying by \(\dot q\):
\begin{equation}
    \dot J(q)\,\dot q=\sum_{j=1}^{T}(\alpha^\top\dot q)_j\,k_\sigma(u,u_j)\Bigl[\frac{(u-u_j)^\top v}{\sigma^2}\,(u-u_j)-v\Bigr]
    \label{eq:rbf-convective}
\end{equation}
where \(v=J(q)\dot q\).

\begin{figure}[!h]
\centering
\colorlet{cman}{green!45!black}
\colorlet{csnap}{red!80!black}
\colorlet{cker}{orange!75!black}
\colorlet{csub}{violet!70!black}
\def\JSNAPS{0.30/0.40/0.5165/0.12, 0.55/1.35/0.3251/0.12, 0.85/0.75/0.1901/0.15,%
  1.10/1.55/-0.0393/0.12, 1.25/0.30/-0.0651/0.33, 1.55/1.10/-0.0111/0.48,%
  1.80/0.55/-0.0227/0.78, 1.95/1.45/-0.0479/0.46, 2.20/0.95/0.1253/0.89,%
  2.45/0.25/0.1261/0.88, 2.60/1.30/0.3020/0.58, 2.85/0.70/0.5349/0.66,%
  3.00/1.55/0.5592/0.25, 0.70/0.10/0.0915/0.12}
\def\JSUB{0.85/0.75/0.1901, 1.55/1.10/-0.0111, 2.45/0.25/0.1261, 2.60/1.30/0.3020}
\newcommand{\jacsheet}{%
  \foreach \X in {0.8,1.6,2.4}{
    \addplot3[draw=cman!45, line width=0.5pt, samples=28, samples y=0, domain=0:1.8]
      (\X, x, {0.35*(\X-1.6)^2 - 0.30*(x-0.9)^2});}
  \foreach \Y in {0.45,0.9,1.35}{
    \addplot3[draw=cman!45, line width=0.5pt, samples=28, samples y=0, domain=0:3.2]
      (x, \Y, {0.35*(x-1.6)^2 - 0.30*(\Y-0.9)^2});}
  \foreach \X in {0,3.2}{
    \addplot3[draw=cman!85, line width=0.7pt, samples=28, samples y=0, domain=0:1.8]
      (\X, x, {0.35*(\X-1.6)^2 - 0.30*(x-0.9)^2});}
  \foreach \Y in {0,1.8}{
    \addplot3[draw=cman!85, line width=0.7pt, samples=28, samples y=0, domain=0:3.2]
      (x, \Y, {0.35*(x-1.6)^2 - 0.30*(\Y-0.9)^2});}}
\newcommand{\jactangent}{%
  \draw[fill=cker!40, fill opacity=0.72, draw=cker, line width=0.7pt]
    (axis cs:1.980,0.240,-0.0771) -- (axis cs:2.620,0.240,0.2365)
    -- (axis cs:2.620,0.960,0.3661) -- (axis cs:1.980,0.960,0.0525) -- cycle;}
\newcommand{\jaclabel}[2]{%
  \node[#1, font=\scriptsize, anchor=west, inner sep=1.2pt]
    at (axis cs:3.55,0.20,-0.05) {#2};
  \draw[#1, -{Latex[length=1.1mm,width=0.9mm]}, line width=0.7pt]
    (axis cs:3.53,0.20,-0.05) -- (axis cs:2.60,0.30,0.20);}
\newcommand{\jacstate}{%
  \node[star, star points=5, star point ratio=2.2, fill=black,
        inner sep=0.7pt] at (axis cs:2.30,0.60,0.1445) {};}
\newcommand{\jacredbox}{%
  \filldraw[fill=csub!12, draw=csub, line width=0.7pt] (0,0) rectangle (3.2,1.8);
  \foreach \f in {0.8,1.6,2.4} \draw[csub!45, line width=0.5pt] (\f,0) -- (\f,1.8);
  \foreach \f in {0.45,0.9,1.35} \draw[csub!45, line width=0.5pt] (0,\f) -- (3.2,\f);}
\newcommand{\jacredstate}{%
  \node[star, star points=5, star point ratio=2.2, draw=black, fill=white,
        line width=0.5pt, inner sep=0.7pt] at (2.30,0.60) {};
  \node[font=\scriptsize, fill=csub!12, inner sep=0.5pt, anchor=east]
    at (2.18,0.60) {$q$};}
\begin{tikzpicture}[font=\footnotesize]
\begin{groupplot}[
  group style={group size=1 by 3, vertical sep=-4mm},
  width=5.4cm, height=3.6cm, hide axis, view={-40}{22},
  xmin=0, xmax=3.2, ymin=0, ymax=1.8, zmin=-0.40, zmax=1.05, clip=false,
]
\nextgroupplot
\jacsheet
\jactangent
\foreach \x/\y/\z/\w in \JSNAPS {
  \edef\tmp{\noexpand\draw[cker, line width=0.9pt, opacity=\w]
    (axis cs:\x,\y,\z) -- (axis cs:2.30,0.60,0.1445);}\tmp
  \edef\tmp{\noexpand\fill[csnap] (axis cs:\x,\y,\z) circle (1.4pt);}\tmp}
\jacstate
\jaclabel{cker}{$J(q)$}
\nextgroupplot
\jacsheet
\jactangent
\foreach \x/\y/\z/\w in \JSNAPS {
  \edef\tmp{\noexpand\fill[csnap!28] (axis cs:\x,\y,\z) circle (1.4pt);}\tmp}
\foreach \x/\y/\z in \JSUB {
  \edef\tmp{\noexpand\draw[cker, line width=0.9pt]
    (axis cs:\x,\y,\z) -- (axis cs:2.30,0.60,0.1445);}\tmp
  \edef\tmp{\noexpand\fill[csnap] (axis cs:\x,\y,\z) circle (1.4pt);}\tmp}
\jacstate
\jaclabel{cker}{$J(q)$}
\nextgroupplot
\jacsheet
\foreach \x/\y/\z in {1.10/1.55/-0.0393, 1.25/0.30/-0.0651, 1.55/1.10/-0.0111,
    1.80/0.55/-0.0227, 1.95/1.45/-0.0479, 2.20/0.95/0.1253, 2.45/0.25/0.1261,
    2.60/1.30/0.3020} {
  \edef\tmp{\noexpand\fill[csnap] (axis cs:\x,\y,\z) circle (1.4pt);}\tmp}
\draw[fill=cker!30, fill opacity=0.5, draw=cker, line width=0.7pt]
  (axis cs:0,0,-0.019) -- (axis cs:3.2,0,0.461)
  -- (axis cs:3.2,1.8,0.371) -- (axis cs:0,1.8,-0.109) -- cycle;
\foreach \x/\y/\z in {0.30/0.40/0.5165, 0.55/1.35/0.3251, 0.85/0.75/0.1901,
    2.85/0.70/0.5349, 3.00/1.55/0.5592, 0.70/0.10/0.0915} {
  \edef\tmp{\noexpand\fill[csnap] (axis cs:\x,\y,\z) circle (1.4pt);}\tmp}
\node[star, star points=5, star point ratio=2.2, fill=black,
      inner sep=0.7pt] at (axis cs:2.30,0.60,0.2957) {};
\node[cker, font=\scriptsize, anchor=west, inner sep=1.2pt]
  at (axis cs:3.55,0.20,-0.05) {$\Phi_{\mathrm f}$};
\draw[cker, -{Latex[length=1.1mm,width=0.9mm]}, line width=0.7pt]
  (axis cs:3.53,0.20,-0.05) -- (axis cs:2.90,0.25,0.40);
\end{groupplot}
\begin{scope}[shift={($(group c1r1.east)+(1.3cm,-0.7cm)$)}, x=0.78cm, y=0.78cm]
  \jacredbox
  \foreach \x/\y/\z/\w in \JSNAPS {
    \draw[cker, line width=0.9pt, opacity=\w] (\x,\y) -- (2.30,0.60);
    \draw[csnap, fill=white, line width=0.6pt] (\x,\y) circle (1.4pt);}
  \jacredstate
\end{scope}
\begin{scope}[shift={($(group c1r2.east)+(1.3cm,-0.7cm)$)}, x=0.78cm, y=0.78cm]
  \jacredbox
  \foreach \x/\y/\z/\w in \JSNAPS {
    \draw[csnap!28, fill=white, line width=0.6pt] (\x,\y) circle (1.4pt);}
  \foreach \x/\y/\z in \JSUB {
    \draw[cker, line width=0.9pt] (\x,\y) -- (2.30,0.60);
    \draw[csnap, fill=white, line width=0.6pt] (\x,\y) circle (1.4pt);}
  \jacredstate
\end{scope}
\begin{scope}[shift={($(group c1r3.east)+(1.3cm,-0.7cm)$)}, x=0.78cm, y=0.78cm]
  \jacredbox
  \foreach \x/\y/\z/\w in \JSNAPS {
    \draw[csnap, fill=white, line width=0.6pt] (\x,\y) circle (1.4pt);}
  \jacredstate
\end{scope}
\foreach \r/\txt in {1/(a), 2/(b), 3/(c)}
  \node[anchor=north, font=\footnotesize]
    at ($(group c1r\r.south)+(2.1cm,0.45cm)$) {\txt};
\node[anchor=south] at ($(group c1r1.north)+(0,-0.35cm)$) {Physical space $\mathbb{R}^n$};
\node[anchor=south] at ($(group c1r1.north east)+(2.55cm,-0.35cm)$) {Reduced space $\mathbb{R}^m$};
\end{tikzpicture}
\caption{Jacobian approximations at the current state (star). (a)~The full Jacobian~\eqref{eq:rbf-tangent-closed} sums over all snapshots. Each line represents a term, and its opacity illustrates the kernel weight. (b)~The subset approximation sums over a leverage-score subset. Faded snapshots are left out. (c)~The constant Jacobian~\eqref{eq:constant-Jacobian-map} uses a fixed kernel-selected basis. The plane is the subspace it spans.}
\label{fig:jacobian-approx}
\end{figure}
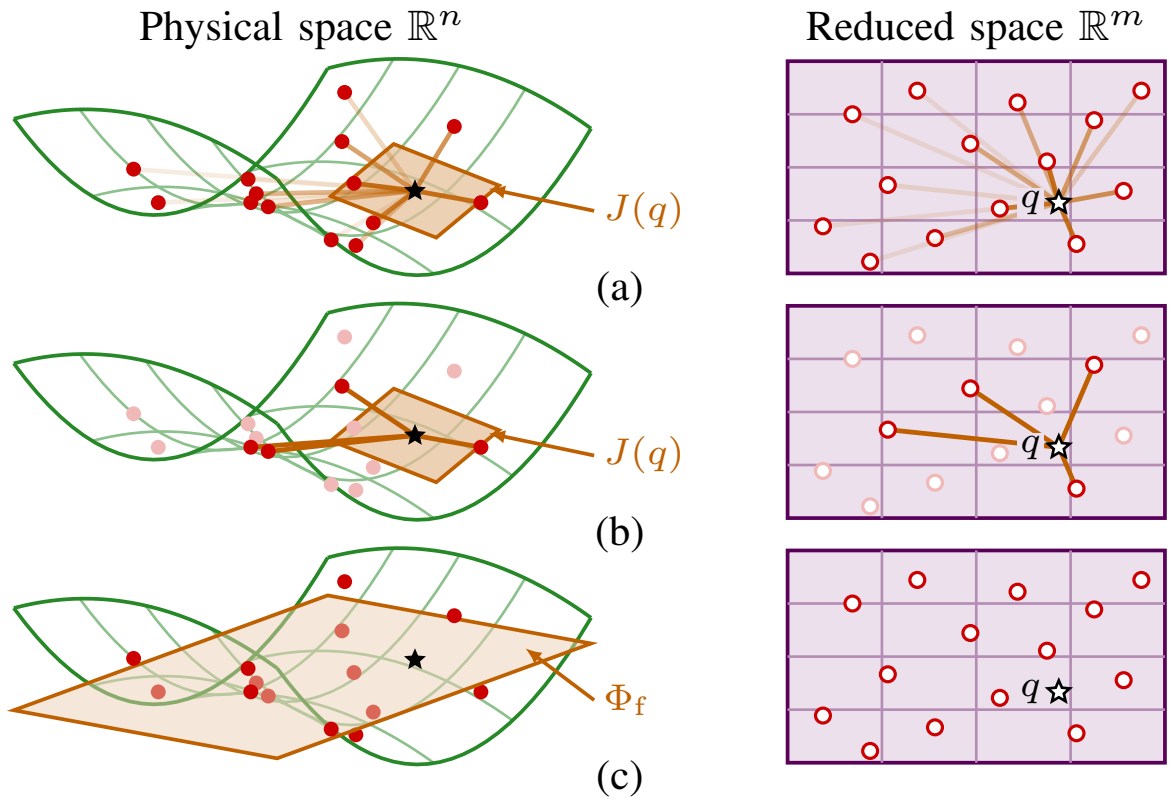

\subsubsection{Jacobian Approximations}
The sum in~\eqref{eq:rbf-tangent-closed} runs over all \(T\) snapshots, so the Jacobian costs \(O(T)\) per step. We present two methods to reduce this cost (Fig.~\ref{fig:jacobian-approx}).

\paragraph{Leverage-score subset approximation}
The first method evaluates the sum~\eqref{eq:rbf-tangent-closed} over a subset of \(T'\ll T\) snapshots.
Bach~\cite[Prop.~2]{bach_equivalence_2017} shows that such kernel expansions can be approximated at an error level \(\eta\) by drawing \(T'\) snapshots with probability proportional to the ridge-leverage score of each snapshot. The \(j\)-th ridge-leverage score and their sum are
\begin{equation}
  \ell_j(\eta)=\bigl[K(K+\eta I)^{-1}\bigr]_{jj},\qquad d(\eta)=\sum_j\ell_j(\eta),
  \label{eq:leverage}
\end{equation}
where \(K\) is the Gram matrix of the snapshots. The sum sets the subset size and we draw \mbox{\(T'=\lceil 1.5\,d(\eta)\rceil\)} snapshots, with \(\eta\) set to \(10^{-10}\) times the largest eigenvalue of \(K\).
Then we fit new weights \(\tilde\alpha_i\in\mathbb R^{T'}\) by least squares to minimize the reconstruction error of the full Jacobian~\eqref{eq:rbf-tangent-closed} on the training snapshots.
Similarly,~\eqref{eq:rbf-convective} can be approximated using the same subset and weights \(\tilde\alpha\).

\paragraph{Constant Jacobian}
The second method uses a constant Jacobian, so its per-step cost vanishes.
We compute the principal directions of the snapshots in the feature space~\eqref{eq:kpca-direction}, then apply the same weights \(\alpha\) to the physical snapshots. This gives a fixed basis in the physical space:
\begin{equation}
\Phi_{\mathrm f}=D\alpha^\top,\qquad J(q)=\Phi_{\mathrm f}
\label{eq:constant-Jacobian-map}
\end{equation}
This results in a linear ROM whose basis is selected by the kernel rather than by POD.

\subsection{Multiple Kernel Learning}
\label{sec:kernel-mix}
The Gaussian kernel presented in \S\ref{sec:kpca-mapping} uses a single hyperparameter, the bandwidth \(\sigma\). This bandwidth is applied to all snapshots. With a narrow bandwidth, the kernel sees only nearby snapshots and the Jacobian~\eqref{eq:rbf-tangent-closed} can become ill-conditioned. With a wide bandwidth, the kernel treats all snapshots in the same way and loses the ability to discriminate between them, so the model approaches a linear ROM.
To cover a wide range of snapshot distances, we propose to use MKL and combine \(L\) Gaussian kernels with different bandwidths~\cite{gonen_multiple_2011}:
\begin{equation}
    k_{\mathrm{mk}}(x,y)=
    \sum_{s=1}^{L}\beta_s
    \exp\!\left(-\frac{\norm{x-y}^2}{2\sigma_s^2}\right)
    \label{eq:mix-kernel}
\end{equation}
The weights satisfy \(\beta_s\ge0\) and \(\sum_s\beta_s=1\).
\(k_{\mathrm{mk}}\) is itself a kernel, so the construction of \S\ref{sec:kpca-mapping} applies unchanged: its centered Gram matrix is the weighted sum \(K_c=\sum_s\beta_s K_{s,c}\), where \(K_{s,c}=\Pi K_s\Pi\) is the centered Gram matrix of member \(s\), and its gradient in~\eqref{eq:kernel-jacobian} is \(\nabla_u k_{\mathrm{mk}}=\sum_s\beta_s\nabla_u k_s\).
Then the Jacobian \(J(q)\) and its time derivative can be computed as in~\eqref{eq:kernel-jacobian} and~\eqref{eq:rbf-convective}.

\begin{figure}[!t]
\centering
\colorlet{cker}{cMix}
\begin{tikzpicture}[font=\footnotesize]
\pgfplotsset{
  every axis/.append style={scale only axis, width=6.5cm,
    tick label style={font=\scriptsize}, label style={font=\scriptsize}},
}
\begin{axis}[name=hist,
  height=2.7cm, xmin=0, xmax=3, ymin=0, ymax=1.15,
  axis x line=none, axis y line*=right,
  ytick={0,0.5,1}, ylabel={Density}, ylabel shift=-3pt,
]
\addplot[ybar interval, draw=black!12, fill=black!12] coordinates {
  (0,0.041) (0.06,0.1839) (0.12,0.2143) (0.18,0.2222) (0.24,0.3254) (0.3,0.4815) (0.36,0.2751)
  (0.42,0.3664) (0.48,0.7857) (0.54,0.7024) (0.6,0.7923) (0.66,0.6521) (0.72,0.6058)
  (0.78,0.7685) (0.84,0.6825) (0.9,0.6455) (0.96,0.787) (1.02,0.8095) (1.08,0.7606)
  (1.14,0.746) (1.2,0.7354) (1.26,0.4987) (1.32,0.5198) (1.38,0.504) (1.44,0.4709) (1.5,0.4749)
  (1.56,0.418) (1.62,0.4392) (1.68,0.3386) (1.74,0.3505) (1.8,0.2857) (1.86,0.2183)
  (1.92,0.1085) (1.98,0.1058) (2.04,0.0728) (2.1,0.0648) (2.16,0.0476) (2.22,0.0437)
  (2.28,0.0317) (2.34,0.0357) (2.4,0.0159) (2.46,0.0146) (2.52,0.0079) (2.58,0) (2.64,0.0079)
  (2.7,0) (2.76,0) (2.82,0.0053) (2.88,0) (2.94,0.0026) (3,0)};
\end{axis}
\begin{axis}[name=sens, at={(hist.south west)}, anchor=south west,
  height=2.7cm, xmin=0, xmax=3, ymin=0, ymax=0.52,
  axis x line*=bottom, axis y line*=left,
  xtick={0,1,2,3}, ytick={0,0.2,0.4},
  xlabel={Normalized distance}, ylabel={Sensitivity}, ylabel shift=-3pt,
  clip=false,
  legend style={at={(0.955,0.99)}, anchor=north east, draw=none, fill=none,
    font=\scriptsize, inner sep=0pt, row sep=-1.5pt},
  legend cell align=left,
]
\addplot[cker!55, line width=0.5pt, domain=0.001:3, samples=200]
  {0.3313*(x^2/0.189749^2)*exp(-x^2/(2*0.189749^2))};
\addlegendentry{Members \(\beta_s S_{\sigma_s}\)}
\addplot[cker!55, line width=0.5pt, domain=0.001:3, samples=200, forget plot]
  {0.2555*(x^2/0.471604^2)*exp(-x^2/(2*0.471604^2))};
\addplot[cker!55, line width=0.5pt, domain=0.001:3, samples=200, forget plot]
  {0.4132*(x^2/1.30263^2)*exp(-x^2/(2*1.30263^2))};
\addplot[cker, line width=1.2pt, domain=0.001:3, samples=200]
  {0.3313*(x^2/0.189749^2)*exp(-x^2/(2*0.189749^2))
  +0.2555*(x^2/0.471604^2)*exp(-x^2/(2*0.471604^2))
  +0.4132*(x^2/1.30263^2)*exp(-x^2/(2*1.30263^2))};
\addlegendentry{MKL kernel \(\sum_s\beta_s S_{\sigma_s}\)}
\draw[black!60, densely dotted] (axis cs:0.2683,0) -- (axis cs:0.2683,0.52)
  node[pos=1, anchor=south, inner sep=1.5pt, font=\scriptsize, black!75] {\(q_5\)};
\draw[black!60, densely dotted] (axis cs:1.8422,0) -- (axis cs:1.8422,0.52)
  node[pos=1, anchor=south, inner sep=1.5pt, font=\scriptsize, black!75] {\(q_{95}\)};
\end{axis}
\draw (sens.north west) -- (sens.north east);
\node[font=\scriptsize, anchor=north] at ([yshift=-20pt]sens.south) {(a)};
\begin{axis}[name=res, at={(sens.south west)}, anchor=north west, yshift=-16mm,
  height=2.0cm, xmin=0.5, xmax=10.5, ymin=0, ymax=0.46,
  xtick={1,...,10}, ytick={0,0.2,0.4},
  xlabel={Number of kernels \(L\)}, ylabel={Residual}, ylabel shift=-3pt,
  legend style={at={(0.98,0.95)}, anchor=north east, draw=none, fill=none,
    font=\scriptsize, inner sep=0pt, row sep=-1pt},
  legend cell align=left,
]
\addplot[cker!45, line width=1.0pt, mark=square*, mark size=1.3pt, mark options={fill=white}] coordinates
  {(1,0.419) (2,0.174) (3,0.084) (4,0.053) (5,0.043) (6,0.035) (7,0.025) (8,0.018) (9,0.017) (10,0.016)};
\addplot[cker, line width=1.0pt, mark=*, mark size=1.4pt] coordinates
  {(1,0.419) (2,0.174) (3,0.105) (4,0.105) (5,0.105) (6,0.105) (7,0.105) (8,0.105) (9,0.105) (10,0.105)};
\draw[black!60, dashed] (axis cs:3,0) -- (axis cs:3,0.46);
\legend{Unrestricted \(\sigma_s\), Restricted \(\sigma_s\)}
\end{axis}
\node[font=\scriptsize, anchor=north] at ([yshift=-20pt]res.south) {(b)};
\end{tikzpicture}
\caption{(a)~Sensitivity of the MKL kernel and its members over the histogram of the pairwise distances of the diamond (\S\ref{sec:nonlinearity}), normalized by their median. (b)~Residual of the optimization \eqref{eq:mkl-optimization} against the number of kernels \(L\), with and without the restriction on \(\sigma_s\) \eqref{eq:mkl-range}. The dashed line marks the selected \(L=3\).}
\label{fig:mkl-sensitivity}
\end{figure}
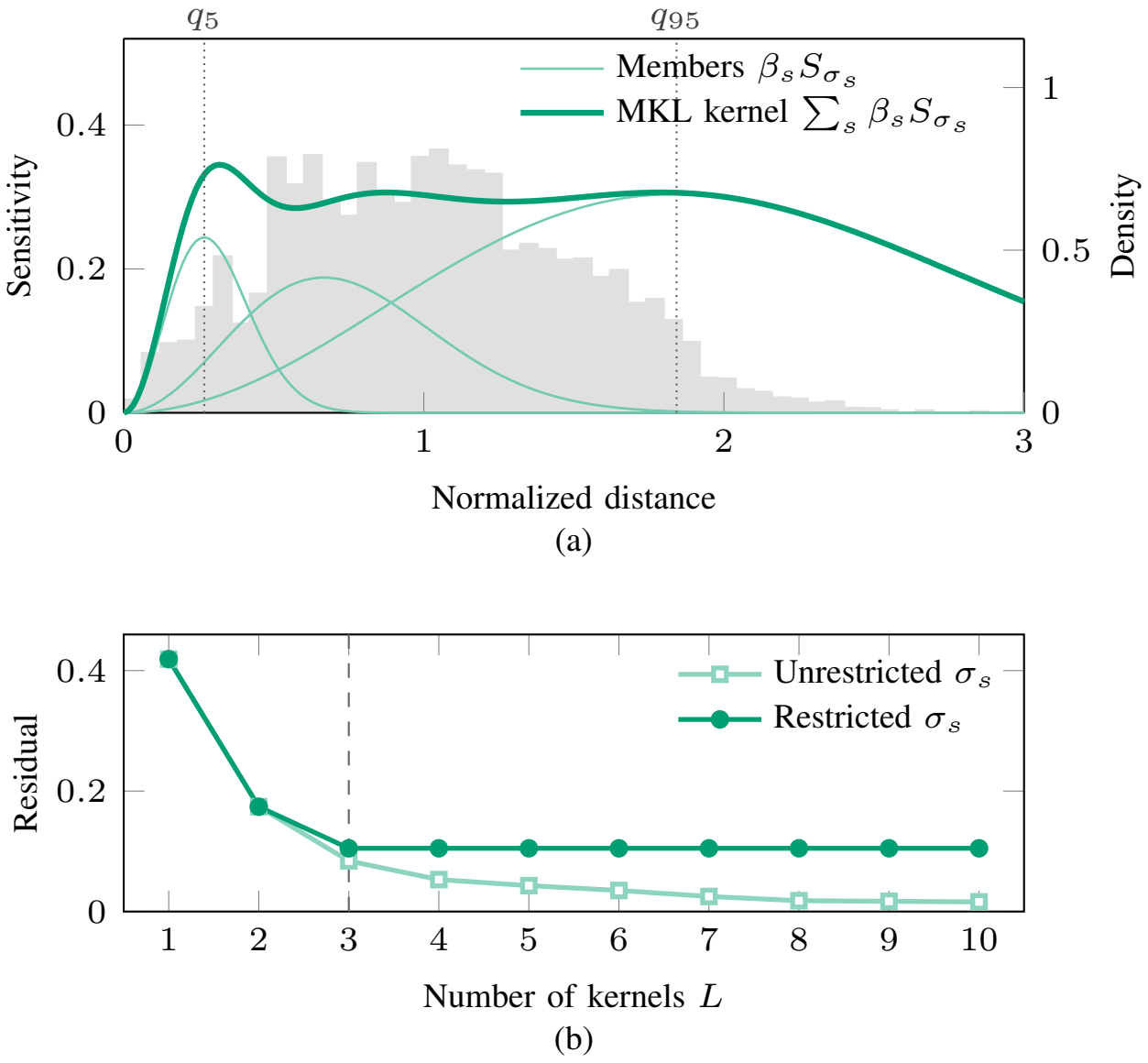

We select the bandwidths \(\sigma_s\) and weights \(\beta_s\) based on the training snapshots by analyzing the distribution of their pairwise distances.
Consider the sensitivity of the Gaussian kernel to the logarithmic distance:
\begin{equation}
    S_\sigma(d)=\left|\frac{\partial k_\sigma(d)}{\partial \log d}\right|
    =\frac{d^2}{\sigma^2}\exp\!\left(-\frac{d^2}{2\sigma^2}\right)
\end{equation}
where \(d\) is the pairwise distance between two snapshots. \(S_\sigma(d)\) is small for \(d\ll\sigma\), where the kernel sees two snapshots as similar, and for \(d\gg\sigma\), where the kernel sees them as different. This sensitivity peaks at \(d=\sqrt2\,\sigma\) with maximum height \(2/e\). A member kernel discriminates best the snapshot pairs whose distance is close to \(\sqrt2\,\sigma_s\).
The MKL kernel~\eqref{eq:mix-kernel} is a weighted sum of member kernels, so its sensitivity is the weighted sum of the member kernel sensitivities. We can therefore aim for an MKL kernel whose sensitivity is flat over the distribution of the pairwise distances, i.e., all snapshot pairs are discriminated equally well. 
To achieve this, we can solve the following optimization problem (Fig.~\ref{fig:mkl-sensitivity}(a)):
\begin{equation}
    \min_{\sigma,\;\beta\ge0}\;\sum_{i<j}\Bigl(\sum_{s=1}^{L}\beta_s S_{\sigma_s}(d_{ij})-1\Bigr)^2
    \label{eq:mkl-optimization}
\end{equation}
where \(d_{ij}=\norm{u_i-u_j}\) is the distance between snapshots \(i\) and \(j\).
In this optimization, \(1\) is an arbitrary constant and the weights \(\beta_s\) are free during the optimization and normalized to sum to one afterward. Since kPCA is invariant to the scale of the kernel, this won't change the resulting reduced model.

By construction, the residual of this optimization will decrease as the number of kernels \(L\) increases. However, we can restrict the bandwidths \(\sigma_s\) to the range of the pairwise distances:
\begin{equation}
    \frac{q_{5}}{\sqrt2}\le\sigma_s\le\frac{q_{95}}{\sqrt2}
    \label{eq:mkl-range}
\end{equation}
where \(q_5\) and \(q_{95}\) are the 5\,\% and 95\,\% quantiles of the pairwise distances. In this way, we ensure that each member kernel is sensitive to part of the distribution within the range of the pairwise distances. Any bandwidth outside this range will have small sensitivity to the pairwise distances in the training set and contribute little to the optimization. At the same time, this restriction makes the residual saturate as \(L\) increases (Fig.~\ref{fig:mkl-sensitivity}(b)), allowing us to pick the value of \(L\) where the residual of the optimization stops decreasing.


\begin{figure*}[!t]
\centering
\newcommand{\scenepic}[1]{\includegraphics[height=3.0cm]{#1_crop.png}}
\newcommand{\ridpic}[1]{\includegraphics[height=3.0cm]{#1_rid.png}}
\scenepic{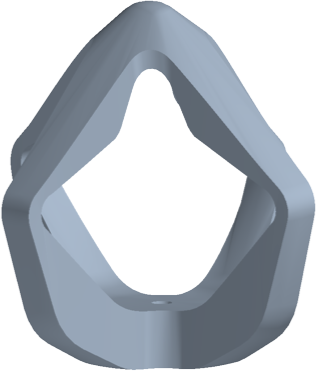}\hfill\scenepic{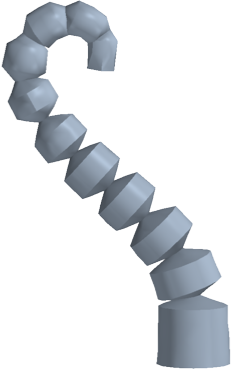}\hfill\scenepic{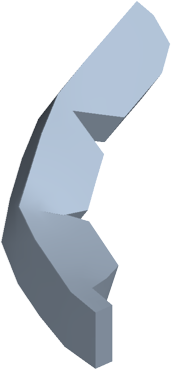}\hfill
\scenepic{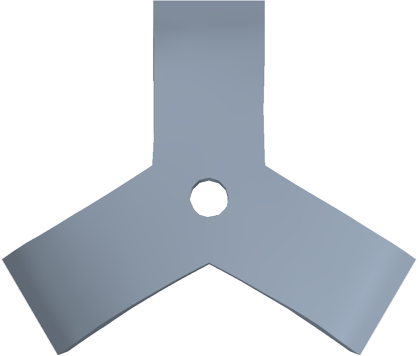}\hfill\scenepic{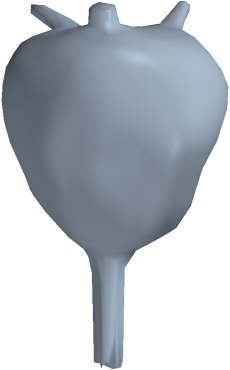}\hfill\scenepic{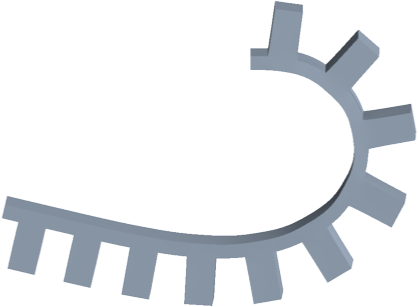}
\par\medskip
\ridpic{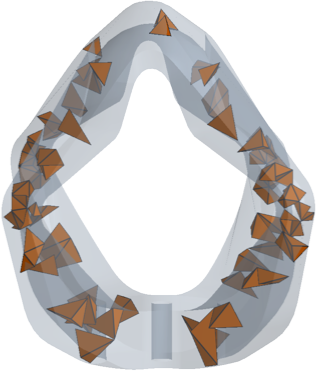}\hfill\ridpic{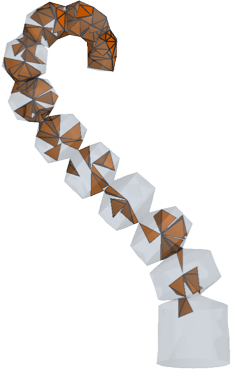}\hfill\ridpic{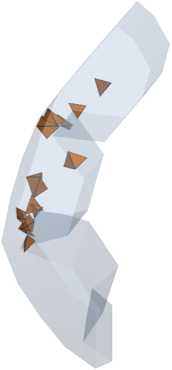}\hfill
\ridpic{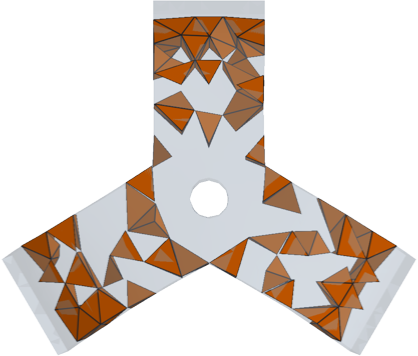}\hfill\ridpic{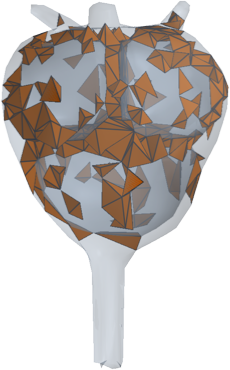}\hfill\ridpic{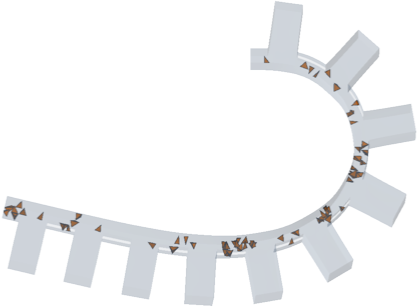}
\caption{Robots in the benchmark. From left to right, diamond, trunk,
finger, tripod, prostate, and PneuNet. Top: robot. Bottom: reduced mesh (RBF).}
\label{fig:benchmark-scenes}
\end{figure*}

The bandwidth placement and the weights are hyperparameters that can strongly affect the performance of the MKL basis. We present one choice that works in practice, and many alternatives are possible~\cite{diez_nonlinear_2021, gonen_multiple_2011}.

\subsection{Other Nonlinear Representations}
\label{sec:alternative-decoders}

Nonlinear MOR needs only the Jacobian \(J\) and its transpose (\S\ref{sec:decoder-interface}). We compare three other nonlinear maps against the RBF kernel. These maps follow the same procedures presented before but use the explicit reconstruction \(u=\Psi(q)\).

\subsubsection{Autoencoder}
We train an autoencoder on the snapshots and use only its decoder as the map, \mbox{\(\Psi(q)=g_\theta(q)\)}~\cite{lee_model_2020}. The encoder and decoder are multilayer perceptrons with three hidden layers and SiLU activations. The Jacobian \(\partial g_\theta/\partial q\) is evaluated by automatic differentiation.

\subsubsection{Quadratic Manifold}
The quadratic map extends the POD basis \(\Phi\) with a quadratic correction \(W\) fitted by least squares~\cite{barnett_quadratic_2022,geelen_operator_2023}: \mbox{\(\Psi(q)=\Phi q+\tfrac12 W(q\otimes q)\)}, where \(\otimes\) is the Kronecker product.

\subsubsection{Residual-Kernel Model}
Similar to the quadratic manifold, this method corrects the POD reconstruction. The correction is expressed in a second POD basis \(\Phi_{\mathrm r}\) fitted to the residuals, with coordinates given by a Gaussian kernel regression on \(q\)~\cite{diez_nonlinear_2021}: \mbox{\(\Psi(q)=\Phi_{\mathrm p}q+\Phi_{\mathrm r}\,C\,k(q)\)}, where \(k(q)=\bigl(k(q,q_1),\ldots,k(q,q_T)\bigr)^\top\) evaluates the kernel at the snapshots' reduced coordinates \(q_j=\Phi_{\mathrm p}^\top u_j\), and \(C\) holds the kernel ridge regression weights. We set the bandwidth to the median pairwise distance of the \(q_j\).

\section{Results}
\label{sec:results}

\subsection{Experimental Setup}
\label{sec:experimental-setup}

To evaluate the proposed nonlinear MOR methods, we use SOFA~\cite{faure_sofa_2012,duriez_control_2013} to simulate the soft robots, generate the full-order model (FOM) data and run the reduced models. Unless noted otherwise, all scenes advance at a time step of \(0.01\,\mathrm{s}\) and use the first-order approximation~\eqref{eq:tangent-galerkin-approx}. The effect of the convective term is evaluated in Sec.~\ref{sec:convective-term}.

\subsubsection{Robots}
The benchmark comprises six soft robots (Table~\ref{tab:benchmark}, Fig.~\ref{fig:benchmark-scenes}). It includes a silicone diamond platform pulled laterally by four cables~\cite{goury_fast_2018}, a continuum trunk bent by four longitudinal cables~\cite{goury_fast_2018}, a two-tendon finger~\cite{coevoet_software_2017} with a second cable routed in the plane orthogonal to the first, a tripod deformed through three servo-driven anchors~\cite{vanneste_anisotropic_2020}, a prostate phantom inflated through three chambers~\cite{tian_active_2025}, and a PneuNet bent by pressurizing a chamber network~\cite{mosadegh_pneumatic_2014}.
The diamond uses a Neo-Hookean hyperelastic material to add material nonlinearity. The other robots use a corotational linear elastic model.

\subsubsection{Training Trajectories}
\begin{figure}[!ht]
\centering
\begin{tikzpicture}
\begin{groupplot}[
  group style={group size=3 by 1, horizontal sep=14pt},
  scale only axis, width=2.35cm, height=1.5cm,
  xmin=0, xmax=1.08, ymin=0, ymax=1.1,
  xtick=\empty, ytick=\empty,
  axis x line=bottom, axis y line=left,
  axis line style={line width=0.5pt, black!70, -{Stealth[length=3pt]}},
  title style={font=\scriptsize\itshape, yshift=-4pt},
  every axis plot/.append style={line width=0.9pt, line join=round, line cap=round},
  samples=200, domain=0:1,
  clip=false,
]
\nextgroupplot[title={Staircase (training)},
               ylabel={\scriptsize Input}, ylabel style={yshift=-6pt}]
\addplot[actA, samples=400] {floor(5*(1-abs(2*x-1))+0.5)/5*0.95};
\nextgroupplot[title={Ramp-and-hold},
               xlabel={\scriptsize Time}, xlabel style={yshift=3pt}]
\addplot[actA] {min(x/0.4,1)*0.8};
\addplot[actB] {min(x/0.4,1)*0.45};
\nextgroupplot[title={Cyclic}]
\addplot[actA] {0.8*max(0, cos(deg(2*pi*2.5*x)))};
\addplot[actB] {0.8*max(0, cos(deg(2*pi*2.5*x - pi/2)))};
\end{groupplot}
\end{tikzpicture}
\caption{Training and evaluation trajectory families, common to all scenes. Different colors show different actuators, driven to different magnitudes or with a phase shift.}
\label{fig:profiles}
\end{figure}
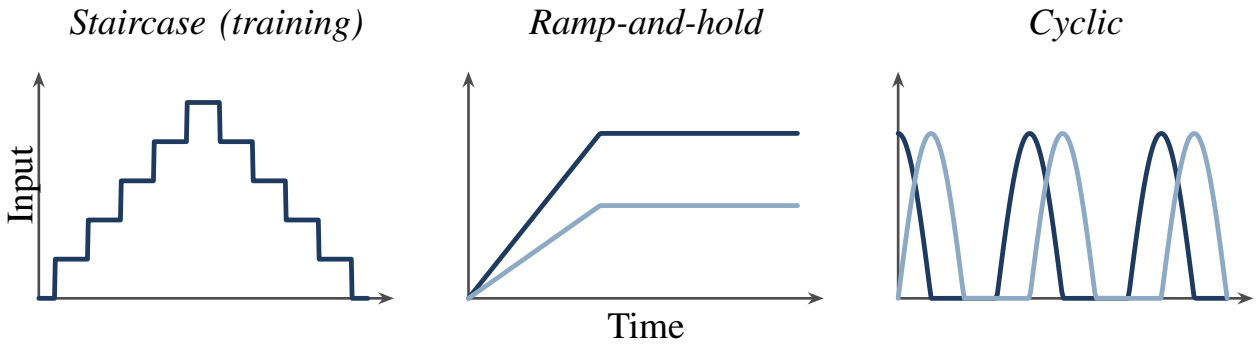

Training trajectories actuate each input independently using a \(20\)-level staircase. The diamond additionally uses one cyclic trajectory (Sec.~\ref{sec:nonlinearity}), and the finger ramps both cables together and one after the other in either order. Cable shortening is capped at \(40\,\mathrm{mm}\) for the diamond and trunk, at \(25\) and \(8\,\mathrm{mm}\) for the flexion and abduction cables of the finger (\({\approx}80^\circ\) and \(24^\circ\) tip rotations), tripod rotation at \(\pi/2\,\mathrm{rad}\), prostate chamber pressure at \(2\,\mathrm{kPa}\), and PneuNet cavity pressure at \(50\,\mathrm{kPa}\). Each reduced model is fitted on these trajectories and evaluated on profiles not used in training: in-distribution inputs, larger amplitudes, new actuator combinations, and oscillatory loading (Fig.~\ref{fig:profiles}).

\begin{table}[!ht]
\caption{Benchmark configurations.}
\label{tab:benchmark}
\centering\footnotesize
\setlength{\tabcolsep}{4.4pt}
\begin{tabular}{l|cccccccc}
\toprule
Scene & Actuation & \(T\) & DOF & \(m\) & \(|\mathcal R|\) & \(K\) & \(L\) & Material \\
\midrule
Diamond     & 4 cables    & 160       & 4,884  & 32 & 88  & 40  & 3 & NH \\
\rowcolor{rowshade}
Trunk       & 4 cables   & 1,280     & 2,127  & 64 & 189 & 160 & 4 & C \\
Finger      & 2 cables    & 1,557     & 3,513  & 8  & 16  & 20  & 4 & C \\
\rowcolor{rowshade}
Tripod      & 3 servos   & 737       & 705    & 26 & 167 & 65  & 4 & C \\
Prostate    & 3 pressures & 800       & 2,733  & 32 & 297 & 80  & 5 & C \\
\rowcolor{rowshade}
PneuNet     & 1 pressure & 1,000     & 32,421 & 6  & 66  & 20  & 5 & C \\
\bottomrule
\end{tabular}
\par\smallskip
{\footnotesize\begin{minipage}{\columnwidth}\raggedright
\(T\): number of snapshots; DOF: full-order size; \(m\): reduced dimension;
\(|\mathcal R|\): reduced mesh size, matched across methods;
\(K\): snapshots kept under sparse sampling;
\(L\): number of kernels in MKL;
C: corotational; NH: Neo-Hookean.
\end{minipage}\par}
\end{table}

\subsubsection{Metrics}
Trajectory accuracy is the relative Frobenius error
\begin{equation}
  e_{\mathrm{disp}} = \frac{\norm{U_{\mathrm{ROM}}-U_{\mathrm{FOM}}}_F}{\norm{U_{\mathrm{FOM}}}_F},
  \label{eq:edisp}
\end{equation}
where \(U\) stacks the displacement over all positional DOFs and non-initial time steps. Reported error is the mean over a scene's evaluation profiles.
Runtime is the mean wall-clock time per step, measured on an Intel Core i7-13850HX.

\subsubsection{Protocol}
Unless noted otherwise, each comparison fixes the reduced dimension \(m\), the material, the evaluation profiles, and the size of the reduced mesh across methods (Table~\ref{tab:benchmark}). Each method selects its own reduced mesh with ECSW.
The RBF bandwidth \(\sigma\) is selected empirically from the kPCA eigenvalue distribution of the training snapshots for several values of \(\sigma\).

Additionally, we test POD and the kernel models under sparse sampling, where each model is trained on \(K\) of the \(T\) training snapshots, equally spaced in time, with \(K \ll T\) (Table~\ref{tab:benchmark}). Only the training data is replaced with the sparse subset, and the rest of the protocol is unchanged.
This subsampling is equivalent to using a larger time step to cover the same temporal range, while keeping the accuracy of the fine simulation.
It widens the gap between consecutive snapshots, which increases the nonlinearity of the deformation represented by the snapshots.
It significantly speeds up the kernel models, so their approximation variants are skipped.

\subsection{Case Study: Hyperelastic Diamond}
\label{sec:nonlinearity}
In this section, we show that the ROM based on kernel PCA outperforms POD on the diamond made of Neo-Hookean hyperelastic material. The hyperelasticity increases its nonlinearity and makes it a good case study for the proposed nonlinear MOR methods.
All experiments use \(m{=}32\). Training combines the staircase trajectories of Sec.~\ref{sec:experimental-setup} with \(16\) snapshots from one cyclic trajectory whose amplitude exceeds every evaluation profile. The four evaluation profiles do not appear in the training data (Fig.~\ref{fig:profiles}): \emph{multi} ramps each cable to a different depth and holds; \emph{rotate} ramps all four cables to one depth; \emph{oscillate} cycles the cables with quarter-period phase shifts; \emph{multitone} cycles them with two superimposed frequencies. The two cyclic profiles run at a different frequency and a smaller amplitude than the cyclic training trajectory.

\subsubsection{Accuracy at the Same Reduced Mesh Size}
\label{sec:diamond-comparison}

\begin{table}[!ht]
\caption{Error and runtime by profile on the diamond.}
\label{tab:diamond-material}
\centering\footnotesize
\setlength{\tabcolsep}{1.9pt}
\begin{tabular}{l|cccccc}
\toprule
Method & Multi & Rotate & Osc. & Multitone & Mean & Runtime \\
\midrule
POD                     & 9.2 & 10.3 & 12.9 & 16.8 & 12.3 & 1.9 \\
\rowcolor{rowshade}
RBF                     & 2.9 & 2.4 & 5.0 & 7.0 & 4.3 & 7.2 \\
RBF, subset (\(T'{=}126\))\(^{*}\) & 2.8 & 2.2 & 4.8 & 6.8 & 4.2 & 5.9 \\[-0.6ex]
\tiny & \tiny\(\pm\)0.1 & \tiny\(\pm\)0.2 & \tiny\(\pm\)0.2 & \tiny\(\pm\)0.2 & \tiny\(\pm\)0.1 & \tiny\(\pm\)0.0 \\
\rowcolor{rowshade}
RBF, const. \(J\)       & 3.3 & 1.5 & 6.7 & 9.2 & 5.2 & 1.9 \\
MKL                & 2.4 & 2.2 & 5.5 & 7.0 & 4.3 & 7.2 \\
\rowcolor{rowshade}
MKL, const. \(J\)       & 5.9 & 6.1 & 8.4 & 10.0 & 7.6 & 1.9 \\
\midrule
\multicolumn{7}{l}{\emph{Sparse sampling, \(40\) of \(160\) snapshots:}}\\
POD                     & 14.9 & 13.6 & 23.4 & 33.1 & 21.3 & 1.9 \\
\rowcolor{rowshade}
RBF                     &  3.3 &  3.0 & 12.2 & 16.1 &  8.6 & 3.4 \\
MKL                &  2.6 &  1.9 & 11.7 & 15.4 &  7.9 & 3.4 \\
\bottomrule
\end{tabular}
\par\smallskip
{\footnotesize\begin{minipage}{\columnwidth}\raggedright
Errors are \(e_{\mathrm{disp}}\) in percent.
Runtime is the mean ms per step; FOM: \(14.4\) ms/step.
The MKL subset is omitted because it keeps all \(160\) terms.
\(^{*}\)Mean and standard deviation over \(5\) random draws.
\end{minipage}\par}
\end{table}

Every kernel model is more accurate than POD on every profile (Table~\ref{tab:diamond-material}, Fig.~\ref{fig:diamond-rollout}). The Jacobian approximations keep most of this accuracy. The subset approximation matches the full RBF.
Interestingly, this approximation sometimes outperforms the full model, which could be the effect of a smoothed reduction manifold. However, this effect depends on the random draw of the subset.
The constant-Jacobian models are more accurate than POD while running as fast.
Runtime is the price of state dependence.
Re-evaluating the Jacobian each step makes the full RBF much more expensive than POD on this small scene.

Under sparse sampling (Table~\ref{tab:diamond-material}, lower block), POD degrades on every profile as the nonlinearity increases, and the kernel models suffer less loss. Both kernel models also run about twice as fast as with the full training set, because only \(40\) kernel terms remain.

\input{fig_diamond_rollout.tex}

\subsubsection{Effect of the Reduced Mesh Size}%
\label{sec:diamond-element-sweep}

\begin{figure}[!ht]
\centering
\begin{tikzpicture}
\begin{axis}[
  width=0.96\linewidth, height=4.3cm,
  ymode=log, log ticks with fixed point,
  xmin=40, xmax=350, ymin=1, ymax=42,
  xtick={50,100,200,300},
  ytick={1,3,10,25},
  scaled y ticks=false,
  y tick label style={/pgf/number format/fixed,
                      /pgf/number format/precision=0},
  xlabel={Assembled elements \(|\mathcal R|\)},
  ylabel={\(e_{\mathrm{disp}}\) (\%)},
  legend style={at={(0.98,0.97)},anchor=north east,legend columns=2,
    draw=black!50, fill=white, font=\scriptsize, column sep=1pt,
    /tikz/every even column/.append style={column sep=4pt},
    inner xsep=4pt, inner ysep=1.5pt, row sep=-1pt,
    legend image code/.code={\draw[mark repeat=2,mark phase=2,#1]
      plot coordinates {(0cm,0cm)(0.24cm,0cm)(0.48cm,0cm)};}},
  legend cell align=left,
  tick label style={font=\scriptsize}, label style={font=\scriptsize},
  ymajorgrids, grid style={gray!18},
]
\addplot[cLin,mark=o,thick,mark size=1.8pt] coordinates
  {(93,7.34)(128,2.47)(172,1.95)(338,1.40)};
\addplot[cRbf,mark=square*,thick,mark size=1.6pt] coordinates
  {(48,12.66)(78,2.81)(114,1.61)(164,1.41)(318,1.56)};
\addplot[cLin,dashed,mark=o,thick,mark size=1.8pt] coordinates
  {(49,18.78)(93,10.75)(128,5.95)(172,4.73)(338,3.91)};
\addplot[cRbf,dashed,mark=square*,thick,mark size=1.6pt] coordinates
  {(48,15.40)(78,4.98)(114,4.78)(164,4.49)(318,4.07)};
\legend{POD: rotate,RBF: rotate,POD: oscillate,RBF: oscillate}
\end{axis}
\end{tikzpicture}
\caption{Diamond error as the reduced mesh grows. The POD rotate trajectory
diverges at \(49\) elements and its curve starts at \(93\).}
\label{fig:diamond-element-sweep}
\end{figure}
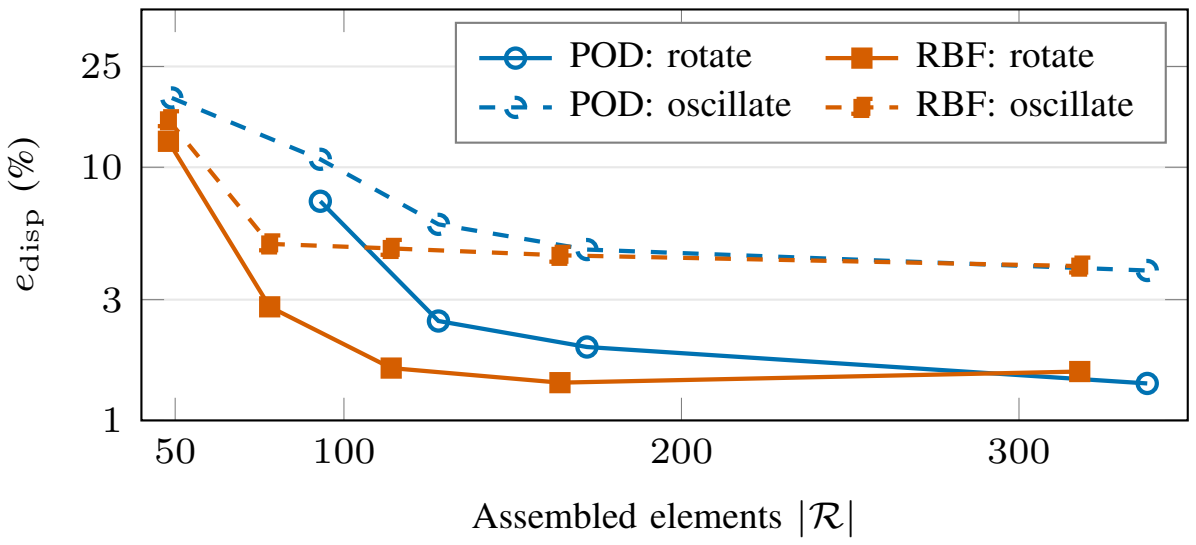

We vary the reduced mesh size and compare both bases (Fig.~\ref{fig:diamond-element-sweep}).
The basis choice matters most when few elements are assembled. With about \(50\) elements, the RBF completes every trajectory while POD diverges on \emph{rotate}. At \(78\) elements, the RBF reaches errors that POD needs more elements to match. As the reduced mesh grows, the two bases reach similar errors. The sweep shows that the kernel basis is more expressive and the linear basis needs more elements for the same accuracy.

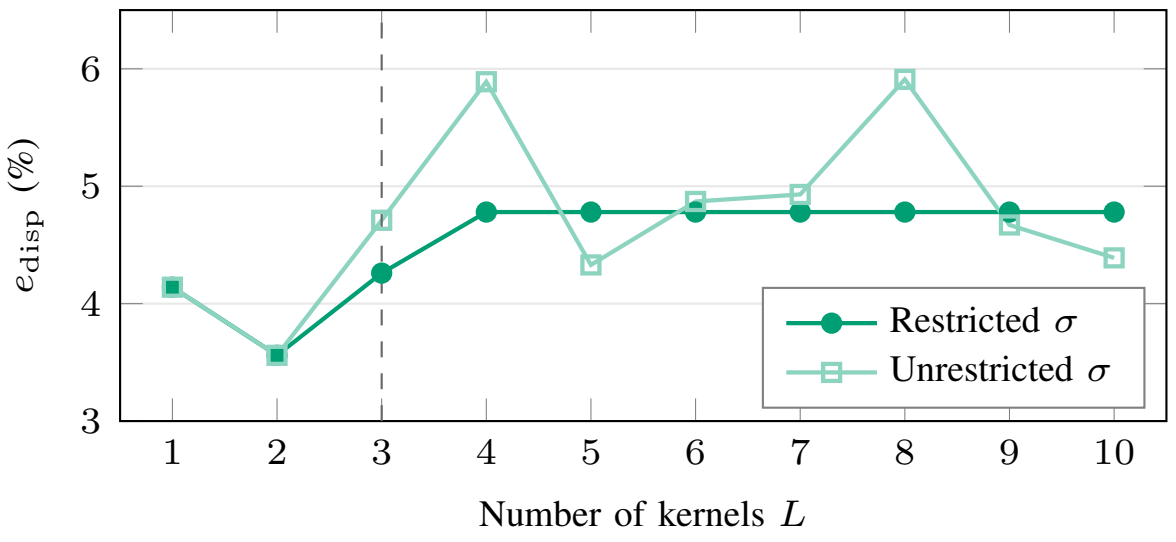
\begin{figure}[!ht]
\centering
\begin{tikzpicture}
\begin{axis}[
  width=0.96\linewidth, height=4.3cm,
  xmin=0.5, xmax=10.5, ymin=3, ymax=6.5,
  xtick={1,...,10}, ytick={3,4,5,6},
  xlabel={Number of kernels \(L\)},
  ylabel={\(e_{\mathrm{disp}}\) (\%)},
  legend style={at={(0.98,0.03)},anchor=south east,
    draw=black!50, fill=white, font=\scriptsize,
    inner xsep=4pt, inner ysep=1.5pt, row sep=-1pt},
  legend cell align=left,
  tick label style={font=\scriptsize}, label style={font=\scriptsize},
  ymajorgrids, grid style={gray!18},
]
\addplot[cMix,mark=*,thick,mark size=1.6pt] coordinates
  {(1,4.14)(2,3.56)(3,4.26)(4,4.78)(5,4.78)(6,4.78)(7,4.78)(8,4.78)(9,4.78)(10,4.78)};
\addplot[cMix!45,mark=square,thick,mark size=1.6pt] coordinates
  {(1,4.14)(2,3.56)(3,4.71)(4,5.89)(5,4.33)(6,4.87)(7,4.93)(8,5.91)(9,4.67)(10,4.39)};
\draw[black!60,dashed] (axis cs:3,3) -- (axis cs:3,6.5);
\legend{Restricted \(\sigma\),Unrestricted \(\sigma\)}
\end{axis}
\end{tikzpicture}
\caption{Diamond error of MKL against the number of kernels. The dashed line marks the selected \(L{=}3\).}
\label{fig:diamond-nkernels}
\end{figure}

\providecommand{\barSolid}[6]{%
  \draw[#1,line width=0.3pt,fill=#1]
    (axis cs:1,{#5-0.06}) rectangle (axis cs:#4,{#5+0.06});
  \draw plot[mark=#2,
    mark options={fill=#1,draw=white,line width=0.2pt,scale=#3/2,#6}]
    coordinates {(axis cs:#4,#5)};}
\providecommand{\barStripe}[6]{%
  \draw[#1,line width=0.3pt,
        pattern={Lines[angle=45,distance=2.4pt,line width=1.3pt]},
        pattern color=#1]
    (axis cs:1,{#5-0.06}) rectangle (axis cs:#4,{#5+0.06});
  \draw plot[mark=#2,
    mark options={fill=white,draw=#1,line width=0.5pt,scale=#3/2,#6}]
    coordinates {(axis cs:#4,#5)};}
\providecommand{\brRbf}[2]{\barSolid{cRbf!75}{*}{1.85}{#1}{#2}{}}
\providecommand{\brSub}[2]{\barSolid{cSub!75}{triangle*}{2.8}{#1}{#2}{}}
\providecommand{\brCj}[2]{\barSolid{cCj!75}{triangle*}{2.8}{#1}{#2}{rotate=180}}
\providecommand{\brMix}[2]{\barSolid{cMix!75}{square*}{1.64}{#1}{#2}{rotate=45}}
\providecommand{\bsPod}[2]{\barStripe{black!70}{*}{1.6}{#1}{#2}{}}
\providecommand{\bsRbf}[2]{\barStripe{cRbf!75}{*}{1.6}{#1}{#2}{}}
\providecommand{\bsMix}[2]{\barStripe{cMix!75}{square*}{1.4}{#1}{#2}{rotate=45}}
\providecommand{\legbarS}[1]{\tikz[baseline=-0.55ex]{%
  \fill[#1] (0,-0.065) rectangle (0.28,0.075);}}
\providecommand{\legbarP}[1]{\tikz[baseline=-0.55ex]{%
  \draw[#1,line width=0.3pt,
        pattern={Lines[angle=45,distance=2.4pt,line width=1.3pt]},
        pattern color=#1] (0,-0.075) rectangle (0.32,0.085);}}
\providecommand{\cutLabel}[2]{\node[anchor=west,font=\tiny,inner sep=0.5pt] at (axis cs:1.565,#2) {#1$\times$};}
\providecommand{\cutSolid}[3]{\draw[#1,line width=0.3pt,fill=#1]
    (axis cs:1,{#2-0.06}) rectangle (axis cs:1.55,{#2+0.06});\cutLabel{#3}{#2}}
\providecommand{\cutStripe}[3]{\draw[#1,line width=0.3pt,
        pattern={Lines[angle=45,distance=2.4pt,line width=1.3pt]},pattern color=#1]
    (axis cs:1,{#2-0.06}) rectangle (axis cs:1.55,{#2+0.06});\cutLabel{#3}{#2}}
\begin{figure*}[!t]
\centering
\begin{tikzpicture}
\pgfplotsset{
  barrow/.style={
    height=7.0cm, scale only axis,
    ytick={1,2,3,4,5,6},
    yticklabels={{Diamond\\[-1.5pt]\tiny POD 12.3\%},{Trunk\\[-1.5pt]\tiny POD 12.7\%},{Finger\\[-1.5pt]\tiny POD 6.0\%},{Tripod\\[-1.5pt]\tiny POD 5.2\%},{Prostate\\[-1.5pt]\tiny POD 10.3\%},{PneuNet\\[-1.5pt]\tiny POD 9.1\%}},
    yticklabel style={align=right,font=\scriptsize},
    ymin=0.50, ymax=6.50, y dir=reverse,
    ytick style={draw=none},
    tick label style={font=\scriptsize},
    label style={font=\scriptsize},
    xmajorgrids=true, ymajorgrids=false,
    grid style={gray!16,line width=0.3pt},
    axis line style={line width=0.4pt},
  },
}
\begin{groupplot}[
  group style={group size=2 by 1, horizontal sep=0.85cm, y descriptions at=edge left},
  set layers,
  barrow]
\nextgroupplot[width=0.32\linewidth,
  xlabel={$e_{\mathrm{disp}}$ relative to POD},
  clip=false,
  xmin=0.2, xmax=1.55, xtick={0.2,0.3,0.4,0.5,0.6,0.7,0.8,0.9,1,1.1,1.2,1.3,1.4,1.5},
  xticklabels={$0.2\times$,,$0.4\times$,,$0.6\times$,,$0.8\times$,,$1\times$,,$1.2\times$,,$1.4\times$,}]
\begin{pgfonlayer}{axis background}
\fill[gray!7] (axis cs:0.2,1.5) rectangle (axis cs:1.55,2.5);
\fill[gray!7] (axis cs:0.2,3.5) rectangle (axis cs:1.55,4.5);
\fill[gray!7] (axis cs:0.2,5.5) rectangle (axis cs:1.55,6.5);
\end{pgfonlayer}
\brRbf{0.352}{0.64}
\brRbf{0.798}{1.64}
\brRbf{0.925}{2.64}
\brRbf{1.026}{3.64}
\brRbf{0.849}{4.64}
\brRbf{0.400}{5.64}
\brSub{0.330}{0.76}
\brSub{0.874}{1.76}
\brSub{0.925}{2.76}
\brSub{0.919}{3.76}
\brSub{0.974}{4.76}
\brSub{0.774}{5.76}
\brCj{0.421}{0.88}
\brCj{0.737}{1.88}
\brCj{0.972}{2.88}
\brCj{1.014}{3.88}
\brCj{1.103}{4.88}
\brCj{0.282}{5.88}
\brMix{0.347}{1.00}
\brMix{0.950}{2.00}
\brMix{0.898}{3.00}
\brMix{0.854}{4.00}
\brMix{0.745}{5.00}
\brMix{0.294}{6.00}
\cutStripe{black!70}{1.16}{1.7}
\bsPod{0.807}{2.16}
\bsPod{0.983}{3.16}
\bsPod{0.877}{4.16}
\bsPod{1.128}{5.16}
\bsPod{1.260}{6.16}
\bsRbf{0.701}{1.28}
\bsRbf{0.781}{2.28}
\bsRbf{1.132}{3.28}
\bsRbf{0.943}{5.28}
\bsRbf{1.124}{6.28}
\bsMix{0.644}{1.40}
\bsMix{0.882}{2.40}
\bsMix{0.951}{3.40}
\bsMix{0.713}{4.40}
\bsMix{1.008}{5.40}
\bsMix{0.801}{6.40}
\bsRbf{0.788}{4.28}
\addplot[black,dashed,dash pattern=on 2pt off 1.6pt,line width=0.5pt,forget plot] coordinates {(1,0.50)(1,6.50)};
\nextgroupplot[width=0.25\linewidth, xmode=log,
  xlabel={Runtime relative to POD},
  xmin=0.68, xmax=80, xtick={1,3,10,30}, xticklabels={$1\times$,$3\times$,$10\times$,$30\times$}]
\begin{pgfonlayer}{axis background}
\fill[gray!7] (axis cs:0.68,1.5) rectangle (axis cs:80,2.5);
\fill[gray!7] (axis cs:0.68,3.5) rectangle (axis cs:80,4.5);
\fill[gray!7] (axis cs:0.68,5.5) rectangle (axis cs:80,6.5);
\end{pgfonlayer}
\brRbf{3.841}{0.64}
\brRbf{10.693}{1.64}
\brRbf{53.403}{2.64}
\brRbf{2.549}{3.64}
\brRbf{4.635}{4.64}
\brRbf{62.404}{5.64}
\brSub{3.116}{0.76}
\brSub{2.173}{1.76}
\brSub{1.884}{2.76}
\brSub{1.119}{3.76}
\brSub{1.382}{4.76}
\brSub{1.920}{5.76}
\brCj{1.013}{0.88}
\brCj{1.015}{1.88}
\brCj{0.986}{2.88}
\brCj{1.001}{3.88}
\brCj{1.001}{4.88}
\brCj{1.006}{5.88}
\brMix{3.869}{1.00}
\brMix{11.293}{2.00}
\brMix{53.200}{3.00}
\brMix{2.509}{4.00}
\brMix{4.561}{5.00}
\brMix{62.988}{6.00}
\bsPod{1.008}{1.16}
\bsPod{1.033}{2.16}
\bsPod{1.006}{3.16}
\bsPod{1.105}{4.16}
\bsPod{1.005}{5.16}
\bsPod{0.980}{6.16}
\bsRbf{1.838}{1.28}
\bsRbf{2.113}{2.28}
\bsRbf{1.281}{3.28}
\bsRbf{1.346}{5.28}
\bsRbf{1.890}{6.28}
\bsMix{1.828}{1.40}
\bsMix{2.086}{2.40}
\bsMix{1.262}{3.40}
\bsMix{1.194}{4.40}
\bsMix{1.321}{5.40}
\bsMix{1.908}{6.40}
\bsRbf{1.184}{4.28}
\addplot[black,dashed,dash pattern=on 2pt off 1.6pt,line width=0.5pt,forget plot] coordinates {(1,0.50)(1,6.50)};
\end{groupplot}
\node[anchor=south,inner sep=0pt,yshift=1.8mm] at ($(group c1r1.north)!0.5!(group c2r1.north)$)
 {\scriptsize\begin{tabular}{@{}c@{}}
 \begin{tabular}{@{}c@{\hspace{1.2mm}}l@{\hspace{2.6mm}}c@{\hspace{1.2mm}}l@{\hspace{2.6mm}}c@{\hspace{1.2mm}}l@{\hspace{2.6mm}}c@{\hspace{1.2mm}}l@{}}
 \legbarS{cRbf!75} & RBF &
 \legbarS{cSub!75} & Subset &
 \legbarS{cCj!75} & Constant $J$ &
 \legbarS{cMix!75} & MKL \\
 \end{tabular}\\[1.5pt]
 \begin{tabular}{@{}l@{\hspace{2mm}}c@{\hspace{1.2mm}}l@{\hspace{2.6mm}}c@{\hspace{1.2mm}}l@{\hspace{2.6mm}}c@{\hspace{1.2mm}}l@{}}
 Sparsely sampled: &
 \legbarP{black!70} & POD &
 \legbarP{cRbf!75} & RBF &
 \legbarP{cMix!75} & MKL \\
 \end{tabular}
 \end{tabular}};
\end{tikzpicture}
\caption{
  Accuracy and runtime of the four kernel methods, normalized per robot to linear POD (dashed line). Reduced dimensions and reduced mesh sizes are listed in Table~\ref{tab:benchmark}. Row labels give the POD mean error. The error bars that exceed the right limit are cut and labelled by their value.
On the trunk, MKL removes its two smallest bandwidths for stability. The sparsely sampled RBF model on the tripod uses the bandwidth selected on the full training set.}
\label{fig:cross-scene-runtime}
\end{figure*}
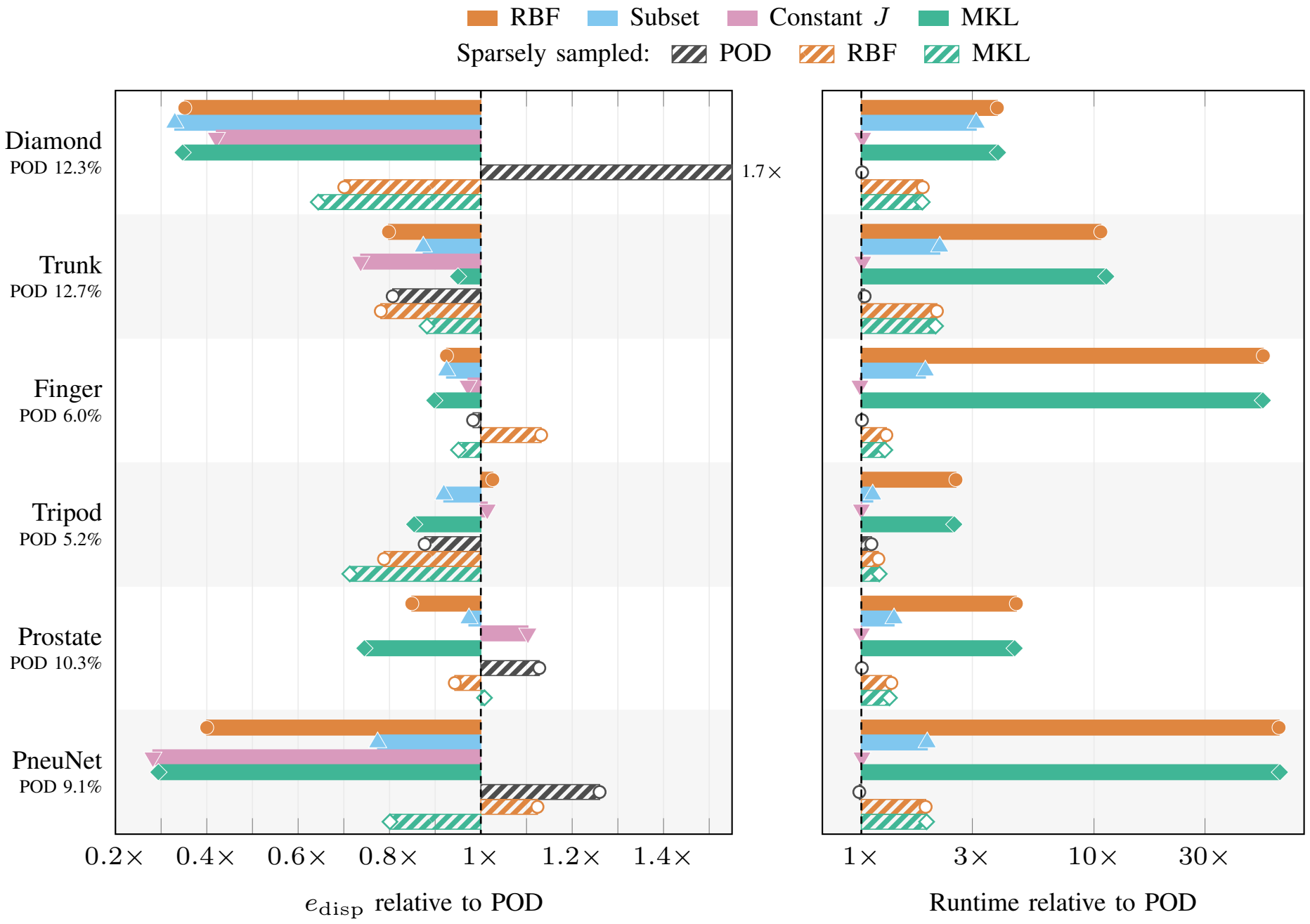

\subsubsection{Effect of the Number of Kernels}%
\label{sec:diamond-nkernels}
In this section, we do an ablation study on the number of kernels \(L\) in the MKL basis. We do a sweep of \(L\) from \(1\) to \(10\), build the ROM with the MKL basis and evaluate the error. The bandwidths and weights are optimized for each \(L\) using the optimization \eqref{eq:mkl-optimization}, with and without the restriction \eqref{eq:mkl-range}. The results are shown in Fig.~\ref{fig:diamond-nkernels}. The error is not monotonic with \(L\) or with the residual of the optimization. The minimum error is reached at \(L=2\) before the optimization saturates. Despite the same residual, \(L=3\) and \(L=4\) with the restriction obtained different kernel combinations and thus produced different errors. The relationship between the kernels and the error is not straightforward and remains an open question.
In the following experiments, we use the optimization with the restriction as the default selection.

\subsection{Benchmarking Nonlinear Methods}
\label{sec:benchmarking-mappings}

In this section, we compare the kernel models with POD across the benchmark, and the nonlinear representations of Sec.~\ref{sec:alternative-decoders} on the diamond and tripod.
In some cases, the reduced model fails to build, because its data collection for ECSW diverges and no reduced mesh is selected. These cases are marked in the benchmark.

\subsubsection{Accuracy and Runtime Across Robots}
\label{sec:other-scenes}

On each robot, at least one kernel model outperforms POD (Fig.~\ref{fig:cross-scene-runtime}). 
The kernel models are more than twice as accurate as POD on the diamond, and MKL is the most accurate model on multiple robots.
This could be the benefit of the kernel's nonlinearity and MKL's ability to capture different scales between the snapshots.
On the tripod, where the deformations are more moderate, the gain over POD is smaller.
For runtime, the constant Jacobian always runs at the same speed as POD. The subset approximation speeds up the RBF kernel, and MKL runs at the same speed as the RBF kernel.

Despite the increased nonlinearity, the sparse sampling does not change the benchmark much. Most models keep their accuracy.
Under sparse sampling, the best kernel model runs near the cost of POD and is more accurate than POD trained on the same sparse data on every robot.
It also stays below the error of POD trained on the full dataset on every robot. Since the two share every other setting, this gain comes from the nonlinear basis alone. This shows that the kernel models remain effective on small training datasets.

\subsubsection{Nonlinear Representations}
\label{sec:mapping-interface-results}

In Table~\ref{tab:decoder-survey}, we compare the kernel models against the three alternative maps. At matched \(m\), POD and all kernel models complete every profile. However, at the present data scale, the autoencoder and the quadratic manifold fail to build on the diamond and are less accurate than POD on the tripod, which could be a result of overparameterization or overfitting. To mitigate the overparameterization, we also tested smaller \(m\) for both, but they are still less accurate than POD, and the quadratic manifold still fails one profile. To address this, we might need bigger training datasets, or adopt architectures more suitable for the problem. The residual kernel completes every profile but is less accurate than POD\@.

\begin{table}[!ht]
\caption{Accuracy and runtime of nonlinear representations.}
\label{tab:decoder-survey}
\centering\footnotesize
\setlength{\tabcolsep}{2.17pt}
\begin{tabular}{l|ccccc}
\toprule
 & & \multicolumn{2}{c}{Diamond, \(m{=}32\)}
   & \multicolumn{2}{c}{Tripod, \(m{=}26\)} \\[0.4ex]
\noalign{\xdef\savedabove{\the\aboverulesep}\xdef\savedbelow{\the\belowrulesep}%
  \global\aboverulesep=0pt\global\belowrulesep=0pt}
\cmidrule(lr){3-4}\cmidrule(l){5-6}
\noalign{\global\aboverulesep=\savedabove\global\belowrulesep=\savedbelow\vskip-\cmidrulewidth}
\rule{0pt}{2.6ex}Method & \(J\) & \(e_{\mathrm{disp}}\) (\%) & Runtime & \(e_{\mathrm{disp}}\) (\%) & Runtime \\
\midrule
POD                      & Const.  & 12.3 & 1.9  & 5.2 & 2.0 \\
\rowcolor{rowshade}
RBF                      & State   & 4.3 & 7.2  & 5.3 & 5.0 \\
RBF, subset              & State   & 4.1 & 5.8  & 4.8 & 2.2 \\
\rowcolor{rowshade}
MKL                 & State   & 4.3 & 7.2  & 4.4 & 4.9 \\
MKL                 & Const.  & 7.6 & 1.9  & 5.0 & 2.0 \\
\rowcolor{rowshade}
Autoencoder              & State   & --- (0/4)\(^{\dagger}\) & ---  & 172.4 & 2.8 \\
Autoencoder, \(m=16\)\(^{*}\)
                         & State   & 24.7 & 2.9  & 105.8 & 2.2 \\
\rowcolor{rowshade}
Quadratic manifold       & State   & --- (0/4)\(^{\dagger}\) & ---  & 14.8 & 2.2 \\
Quadratic, \(m=8\)\(^{*}\)
                         & State   & 13.9 (3/4) & 1.2  & 49.3 & 1.8 \\
\rowcolor{rowshade}
Residual kernel          & State   & 13.9 & 2.6  & 9.5 & 2.1 \\
\bottomrule
\end{tabular}
\par\smallskip
{\footnotesize\begin{minipage}{\columnwidth}\raggedright
Errors are mean \(e_{\mathrm{disp}}\) over successful profiles.
Parentheses report successful/total profiles when a method does not complete
all evaluations. Runtime is the mean ms per step; FOM: \(14.4\) and \(2.4\) ms/step.
\(^{*}\)Run at the \(m\) shown in the row label.
\(^{\dagger}\)The model cannot be built.
\end{minipage}\par}
\end{table}


\begin{figure*}[!t]
\centering
\begin{tikzpicture}
\begin{groupplot}[
  group style={group size=2 by 4, horizontal sep=14mm, vertical sep=-8mm},
  width=6.5cm, view={-30}{22}, unit vector ratio=1 1 1, hide axis, clip=false,
  xmin=-11, xmax=11, ymin=-11, ymax=11, zmin=-0.7, zmax=2.2,
]
\nextgroupplot
\addplot3[black!70, dashed, line width=0.6pt] table[x=gx, y=gy, z=gz] {fig_inverse_paths_circle.txt};
\addplot3[black!70, line width=1pt] table[x=fx, y=fy, z=fz] {fig_inverse_paths_circle.txt};
\nextgroupplot
\addplot3[black!70, dashed, line width=0.6pt] table[x=gx, y=gy, z=gz] {fig_inverse_paths.txt};
\addplot3[black!70, line width=1pt] table[x=fx, y=fy, z=fz] {fig_inverse_paths.txt};
\nextgroupplot
\addplot3[black!70, dashed, line width=0.6pt] table[x=gx, y=gy, z=gz] {fig_inverse_paths_circle.txt};
\addplot3[cLin, line width=1pt] table[x=lx, y=ly, z=lz] {fig_inverse_paths_circle.txt};
\nextgroupplot
\addplot3[black!70, dashed, line width=0.6pt] table[x=gx, y=gy, z=gz] {fig_inverse_paths.txt};
\addplot3[cLin, line width=1pt] table[x=lx, y=ly, z=lz] {fig_inverse_paths.txt};
\nextgroupplot
\addplot3[black!70, dashed, line width=0.6pt] table[x=gx, y=gy, z=gz] {fig_inverse_paths_circle.txt};
\addplot3[cRbf, line width=1pt] table[x=rx, y=ry, z=rz] {fig_inverse_paths_circle.txt};
\nextgroupplot
\addplot3[black!70, dashed, line width=0.6pt] table[x=gx, y=gy, z=gz] {fig_inverse_paths.txt};
\addplot3[cRbf, line width=1pt] table[x=rx, y=ry, z=rz] {fig_inverse_paths.txt};
\nextgroupplot
\addplot3[black!70, dashed, line width=0.6pt] table[x=gx, y=gy, z=gz] {fig_inverse_paths_circle.txt};
\addplot3[cMix, line width=1pt] table[x=mx, y=my, z=mz] {fig_inverse_paths_circle.txt};
\nextgroupplot
\addplot3[black!70, dashed, line width=0.6pt] table[x=gx, y=gy, z=gz] {fig_inverse_paths.txt};
\addplot3[cMix, line width=1pt] table[x=mx, y=my, z=mz] {fig_inverse_paths.txt};
\draw[black, line width=0.7pt] (axis cs:7,-20,-0.7) -- (axis cs:12,-20,-0.7)
  node[midway, below, font=\scriptsize] {\(5\,\mathrm{mm}\)};
\draw[black, line width=0.7pt] (axis cs:12,-20,-0.7) -- (axis cs:12,-20,1.3)
  node[midway, right, font=\scriptsize] {\(2\,\mathrm{mm}\)};
\end{groupplot}
\node[anchor=north, font=\footnotesize, yshift=3.5mm] at (group c1r4.south) {(a) Rest-height circle};
\node[anchor=north, font=\footnotesize, yshift=3.5mm] at (group c2r4.south) {(b) Figure-eight};
\foreach \r/\name/\ea/\eb in {1/FOM/0.0/1.9, 2/POD/13.0/25.1, 3/RBF/4.0/10.0, 4/MKL/1.5/4.5} {
  \node[anchor=west, font=\footnotesize, xshift=-7mm] at (group c1r\r.west) {\name};
  \node[anchor=west, font=\scriptsize, xshift=-6mm] at (group c1r\r.east) {\(e_{\mathrm{track}}=\ea\,\%\)};
  \node[anchor=west, font=\scriptsize, xshift=-6mm] at (group c2r\r.east) {\(e_{\mathrm{track}}=\eb\,\%\)};
}
\end{tikzpicture}
\caption{Tip trajectories under inverse control on the diamond. Dashed: commanded tip path. Solid: tip of the full-order model, driven by the full-order controller (top row) or by the actuation computed by each reduced controller (other rows).}
\label{fig:inverse-paths}
\end{figure*}
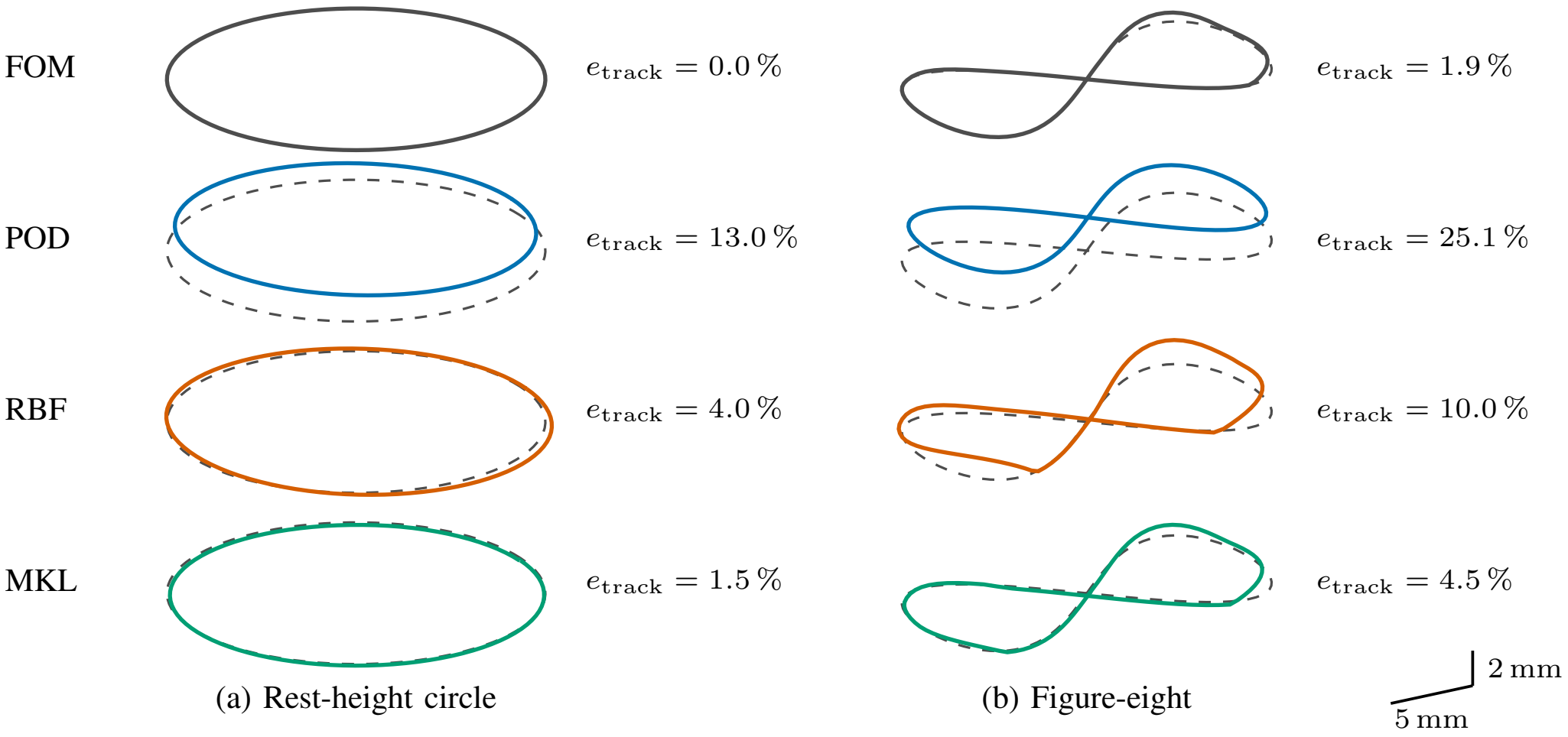

\subsection{Inverse-Control Deployment}
\label{sec:inverse-control}
In this section, we deploy the reduced models inside an inverse controller, showing that the kernel models track a commanded tip trajectory more accurately than POD. At each time step, the inverse problem is formulated as a constrained quadratic program that finds the cable actuation minimizing the distance to the commanded tip positions~\cite{coevoet_software_2017}.

We track the tip of the Neo-Hookean diamond. The three commands are a \(10\,\mathrm{mm}\)-radius circle at the resting tip height, the same circle shifted \(4.6\,\mathrm{mm}\) downward, and a planar figure-eight at the shifted height. The reduced models are fitted on the same snapshots as the preceding experiments, with no data from the tracking tasks. The reduction settings match Sec.~\ref{sec:diamond-comparison}. Accuracy is evaluated by replaying each controller's actuation on the full-order model.

\begin{table}[!ht]
\caption{Inverse control accuracy and runtime on the diamond.}
\label{tab:inverse-control}
\centering\footnotesize
\setlength{\tabcolsep}{3pt}
\begin{tabular}{l|ccc}
\toprule
Method & \(e_{\mathrm{track}}\) (\%) & Runtime & Speedup \\
\midrule
Full order                     & 1.3          & 13.8 & 1.00 \\
\rowcolor{rowshade}
POD                            & 18.6         & 1.9  & 7.35 \\
RBF                            & 8.1          & 7.3  & 1.89 \\
\rowcolor{rowshade}
RBF, subset                    & 7.4          & 6.1  & 2.28 \\
MKL                       & 3.3          & 7.3  & 1.89 \\
\rowcolor{rowshade}
MKL, const. \(J\)              & 8.9          & 1.9  & 7.33 \\
\bottomrule
\end{tabular}
\par\smallskip
{\footnotesize\begin{minipage}{\columnwidth}\raggedright For each command, \(e_{\mathrm{track}}\) is the mean tip-to-goal distance after the initial ramp, normalized by that trajectory's mean commanded displacement. Runtime is the mean ms per step. Speedup is measured for the QP loop relative to the FOM.
\end{minipage}\par}
\end{table}

Across the three commands, every kernel model improves on POD, reducing the mean tracking error by more than two times (Table~\ref{tab:inverse-control}). The constant-Jacobian MKL model runs at the cost of POD and still keeps most of the improvement.

On the rest-height circle (Fig.~\ref{fig:inverse-paths}(a)), all three models stay under \(0.6\,\mathrm{mm}\) horizontally. Vertically, POD holds the full-order tip about \(1.2\,\mathrm{mm}\) above the goal for the whole trajectory, while both kernel models stay within \(0.6\,\mathrm{mm}\). This vertical offset is almost all of POD's tracking error.
On the figure-eight (Fig.~\ref{fig:inverse-paths}(b)), the POD offset grows to about \(1.8\,\mathrm{mm}\). The RBF model follows the goal closely overall, with small vertical oscillations, whereas MKL stays closer to the goal.

\subsection{Convective Term}
\label{sec:convective-term}

\subsubsection{Revisiting the Diamond Case Study}
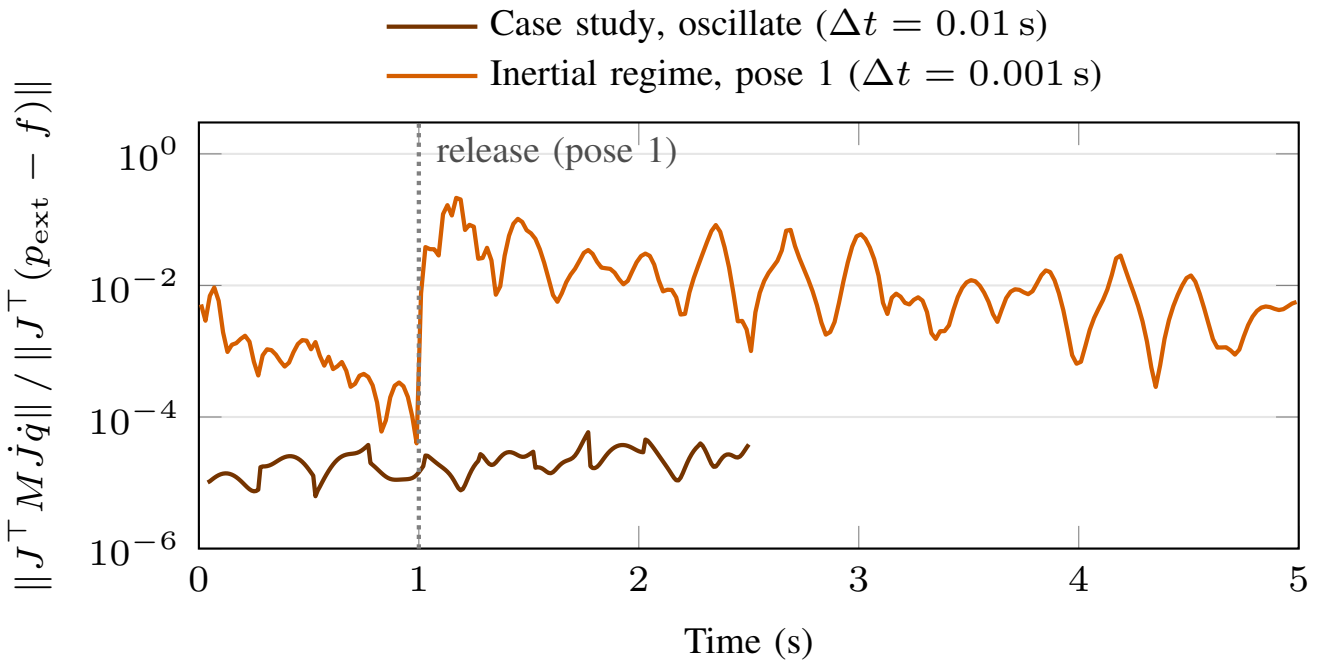
\begin{figure}[!ht]
\centering
\begin{tikzpicture}
\begin{axis}[
  width=\linewidth, height=4.4cm,
  ymode=log, ymin=1e-6, ymax=3,
  ytick={1e-6,1e-4,1e-2,1},
  xmin=0, xmax=5, xtick={0,1,2,3,4,5},
  xlabel={Time (s)},
  ylabel={\(\norm{J^\top M\dot J\dot q}\,/\,\norm{J^\top(p_{\mathrm{ext}}-f)}\)},
  unbounded coords=discard, filter discard warning=false,
  tick label style={font=\scriptsize}, label style={font=\scriptsize},
  ymajorgrids, grid style={gray!20},
  legend style={at={(0.5,1.03)}, anchor=south, draw=none, fill=none,
    font=\scriptsize, inner xsep=3pt, inner ysep=1pt, row sep=-1pt},
  legend cell align=left,
  every axis plot/.append style={thick, line join=round},
]
\addplot[cRbf!55!black, restrict x to domain=0.035:5] table[x index=0, y index=1] {fig_convective_ratio_oscillate_rbf_mkl.txt};
\addplot[cRbf, each nth point=2] table[x index=0, y index=1] {fig_convective_ratio_release_rbf_mkl.txt};
\draw[black!50, densely dotted, line width=0.8pt] (axis cs:1,1e-6) -- (axis cs:1,3);
\node[font=\scriptsize, text=black!70, anchor=north west, inner sep=1.5pt] at (axis cs:1.04,2.5) {release (pose~1)};
\legend{Case study{,} oscillate (\(\Delta t=0.01\,\mathrm{s}\)), Inertial regime{,} pose~1 (\(\Delta t=0.001\,\mathrm{s}\))}
\end{axis}
\end{tikzpicture}
\caption{Relative impact of the convective term on the RBF model, measured by the ratio of the projected convective term \(J^\top M\dot J\dot q\) to the projected internal and gravity force term \(J^\top(p_{\mathrm{ext}}-f)\) during the evaluation runs, for the oscillate profile of the case study and for pose~1 of Table~\ref{tab:release}.}
\label{fig:convective-ratio}
\end{figure}

In the previous experiments, the convective term \mbox{\(C_r(q, \dot q) \dot q = J(q)^\top M \dot J(q)\,\dot q\)} was omitted as it is quadratic in \(\dot q\) and thus small when the robot moves slowly.
We now add the convective term back to the reduced models built using RBF and rerun the evaluation profiles of Sec.~\ref{sec:diamond-comparison} to quantify its impact.
The addition of the convective term changes the error for the RBF models by at most \(0.02\) percentage points, essentially no effect.
This can be explained by the fact that the magnitude of the convective term is very small compared to the other terms. As shown in Fig.~\ref{fig:convective-ratio}, it is at most \(0.006\%\) of the internal and gravity force terms during the oscillate profile.
However, the inclusion of the convective term adds about \(40\%\) to the runtime.
This runtime cost is particularly high because the convective term is computed over every node, and it could be reduced by hyper-reduction if needed.

\subsubsection{Inertial-Regime Case Study}

In order to better understand the impact of the convective term, we construct a more dynamic case where the convective term is meaningful based on the previous analysis.
We increase the mass of the diamond and reduce its gravity to keep the same static load.
The convective term is applied explicitly as an additional force. It is evaluated at the start of the time step while all the other terms are evaluated at the end.
This creates a lag of one time step.
The error from this lag is proportional to the time step \(\Delta t\) and to the relative rate of change of the Jacobian, which~\eqref{eq:rbf-tangent-closed} and~\eqref{eq:rbf-convective} give as \(\norm{\dot J}/\norm{J}\sim\norm{v}/\sigma\).
To minimize this error, we use a small time step of  \(0.001\,\mathrm{s}\).
Each of the 16 training trajectories pulls a combination of cables to \(15\,\mathrm{mm}\) over \(0.5\,\mathrm{s}\), holds them for \(0.5\,\mathrm{s}\), then releases them so the diamond moves freely for the remaining \(4\,\mathrm{s}\). Recording the state every \(0.03\,\mathrm{s}\) gives \(T{=}2688\) snapshots.
Each model, with \(m{=}32\) and \(|\mathcal R|{=}88\), is evaluated from two pulled poses using the same release schedule. Pose~1 pulls two adjacent cables by \(18\) and \(8\,\mathrm{mm}\), pose~2 the opposite two by \(9\) and \(16\,\mathrm{mm}\).
The convective term is added at deployment to the same reduced models for comparison.

In this dynamic scene (Table~\ref{tab:release}), POD is not suitable for this application and fails to reproduce the motion, while RBF models are still relatively accurate.
The inclusion of the convective term improves the accuracy of the RBF models.
As shown in Fig.~\ref{fig:convective-ratio}, the magnitude of the convective term reaches up to about \(25\%\) of the internal and gravity force terms. 
This improvement is larger for the RBF than for the RBF subset, possibly because the Jacobian approximation introduces errors that the convective term does not correct.
Additionally, with a small enough time step, the error from applying the term explicitly is small, so its benefit outweighs this error.

\begin{table}[!ht]
\caption{Error after release on the diamond with and without the convective term.}
\label{tab:release}
\centering\footnotesize
\setlength{\tabcolsep}{6pt}
\begin{tabular}{l|ccc}
\toprule
Method & Term & Pose 1 & Pose 2 \\
\midrule
POD                        & off & 57.7 & 46.8 \\
\midrule[\cmidrulewidth]
RBF                        & off & 8.2 & 8.4 \\
\rowcolor{rowshade}
\cellcolor{white}          & on  & 7.3 & 6.5 \\
\midrule[\cmidrulewidth]
RBF, subset                & off & 7.8 & 8.8 \\
\rowcolor{rowshade}
\cellcolor{white}(\(T'{=}477\)) & on  & 7.3 & 7.1 \\
\bottomrule
\end{tabular}
\par\smallskip
{\footnotesize\begin{minipage}{\columnwidth}\raggedright
Errors are \(e_{\mathrm{disp}}\) in percent.
\end{minipage}\par}
\end{table}

\section{Conclusion and Future Work}
\label{sec:conclusion}

We proposed an MOR pipeline for soft robots based on a nonlinear deformation map. Its reduced basis changes as the robot deforms. Any map with a computable Jacobian can be used. We investigated one learned with kernel PCA. A subset approximation and a constant-Jacobian version reduce its cost, and MKL combines several bandwidths to cover a wide range of snapshot distances. The pipeline is implemented in the SOFA MOR plugin.

On each robot in the benchmark, at least one kernel model is more accurate than linear POD at the same reduced dimension and reduced mesh size. 
The kernel models' advantage is largest on the hyperelastic diamond and the PneuNet.
The subset approximation runs faster and keeps the accuracy of the exact Jacobian on most robots. The constant-Jacobian variant is a linear model with a kernel-selected basis and runs at the cost of POD. It keeps most of the kernel advantage on scenes like the diamond, but loses it on the two-tendon finger, possibly due to the larger deformation range and rotational motion.
The kernel advantage persists in inverse control.
This advantage survives training with sparse datasets. The best kernel model stays more accurate than POD trained on the same sparse data on every robot and runs near its cost.
The previous experiments omitted the convective term that the state-dependent basis introduces. We show in a case study that this term is almost negligible in the working range of the benchmark, and construct an inertial-regime case to show that it improves the RBF models with a small time step.

The study is carried out in simulation, which validates the feasibility, accuracy and runtime of the proposed pipeline. Physical experiments will introduce additional challenges such as material hysteresis, friction, manufacturing defects, and sensor noise.
We keep the study in simulation to isolate the performance of the adaptive reduced basis from these effects.
Moreover, the reduced dimension and the assembly tolerance are still set by hand.
We proposed a hyperparameter selection process for the MKL models, and it shows decent results in the experiments.
But it is not optimal, and the hyperparameter selection still needs to be improved to make the pipeline more robust.
Additionally, maps such as autoencoders have shown promise in the literature, and may do better with a larger training set and an architecture that exploits the spatial structure of the snapshots, such as PointNet~\cite{charles_pointnet_2017}.
Future work will move to real-world robots, with noise-robust snapshot sampling to bridge the sim-to-real gap, add contact, select the hyperparameters automatically, and revisit the other nonlinear maps.
Another direction is to extend the snapshots with the velocity of the robot to learn a map that captures the dynamics of the robot better and allows for reproducing more complex dynamic scenarios.
However, the collection and use of such velocity data remain open questions.




\section*{ACKNOWLEDGMENT}
This work was supported in part by the French government, under the management of the \textit{Agence Nationale de la Recherche} (ANR), as part of the “France 2030” program (grant ANR-23-IACL-0008, PR[AI]RIE-PSAI project; and grant ANR-22-EXOD-0008, PEPR O2R–AS4 project) and by the ANR Region Hauts-de-France and the University of Lille under grant ALRC 2.0-001143(P) . It also received support from the European Union through the ARTIFACT project (Grant Agreement No. 101165695).



\bibliographystyle{IEEEtran}
\bibliography{references}

\end{document}